\documentclass[letterpaper]{article} % DO NOT CHANGE THIS
\usepackage[preprint]{aaai2027}
\usepackage[hyphens]{url}  % DO NOT CHANGE THIS
\usepackage{graphicx} % DO NOT CHANGE THIS
\usepackage{natbib}  % DO NOT CHANGE THIS AND DO NOT ADD ANY OPTIONS TO IT
\usepackage{caption} % DO NOT CHANGE THIS AND DO NOT ADD ANY OPTIONS TO IT
\usepackage{algorithm}
\usepackage{algorithmic}

\usepackage{newfloat}
\usepackage{listings}
\DeclareCaptionStyle{ruled}{labelfont=normalfont,labelsep=colon,strut=off} % DO NOT CHANGE THIS
\floatstyle{ruled}
\newfloat{listing}{tb}{lst}{}
\floatname{listing}{Listing}

\usepackage{booktabs}
\usepackage{amsmath}
\usepackage{amssymb}
\usepackage{multirow}
\usepackage{array} % Required by supplementary-material tables
\newcolumntype{L}[1]{>{\raggedright\arraybackslash}p{#1}} % Left-aligned fixed-width column
\graphicspath{{figs/}{Figures/}} % Main-paper and supplementary figures

\newcommand{\ted}{RGBT-TED}
\newcommand{\rgbtted}{RGBT234-TED}
\newcommand{\lasherted}{LasHeR-TED}

\title{Beyond Missing Modalities: A Dynamic Target-Evidence Degradation Benchmark and Observability-Tempered State Innovation Diffusion for RGB--T Tracking}

\author{
	Shenghui Huang\textsuperscript{\rm 1,\rm 2}\equalcontrib,
	Juanfeng Yang\textsuperscript{\rm 1}\equalcontrib,
	Yuqi Wang\textsuperscript{\rm 3},
	Lingwei Dang\textsuperscript{\rm 1},
	Shuai Tang\textsuperscript{\rm 1},
	Qingxin Xiao\textsuperscript{\rm 1},
	Longkun Zou\textsuperscript{\rm 2},
	Ke Chen\textsuperscript{\rm 2}\corresponding,
	Qingyao Wu\textsuperscript{\rm 1}\corresponding
}

\affiliations{
	\textsuperscript{\rm 1}South China University of Technology, Guangzhou, China\\
	\textsuperscript{\rm 2}Pengcheng Laboratory, Shenzhen, China\\
	\textsuperscript{\rm 3}Faculty of Information Science and Computing, University of Macau, Macau, China\\
	ftshhuang@mail.scut.edu.cn,
	chenk02@pcl.ac.cn,
	qyw@scut.edu.cn
}

\begin{document}

\maketitle

\begin{abstract}
	RGB--thermal tracking benefits from complementary cross-modal cues, whereas recent modality-missing methods primarily address complete modality absence.
	In practice, however, modality availability does not guarantee usable target evidence, which may be degraded, stale, misleading, or effectively absent.
	We term this failure mode dynamic target-evidence degradation and introduce RGBT-TED, a benchmark that systematically varies affected modalities, degradation severity, and temporal lifecycle while preserving the original target trajectories and annotations.
	We cast tracking as partially observable state estimation and propose Observability-Tempered State Innovation Diffusion (OTSID).
	OTSID estimates token-wise observability from modality availability, repetition-based temporal validity, target relevance, and relative response reliability.
	It then selects the highest-observability tokens across modalities to derive an evidence representation and a scalar observation strength.
	Rather than diffusing the absolute state, OTSID diffuses the innovation relative to a temporal prediction and uses the estimated strength to temper the observation-conditioned correction.
	Experiments across Standard, graded degradation, hard modality missingness, and degradation lifecycles validate the proposed benchmark and framework.
\end{abstract}

%\begin{links}
%%    \link{Code}{https://aaai.org/example/code}
%%    \link{Datasets}{https://aaai.org/example/datasets}
%    \link{Extended version}{https://arxiv.org/abs/xxxxxxxx}
%\end{links}

\section{Introduction}

\begin{figure}[t]
	\centering
	\includegraphics[width=0.96\linewidth]{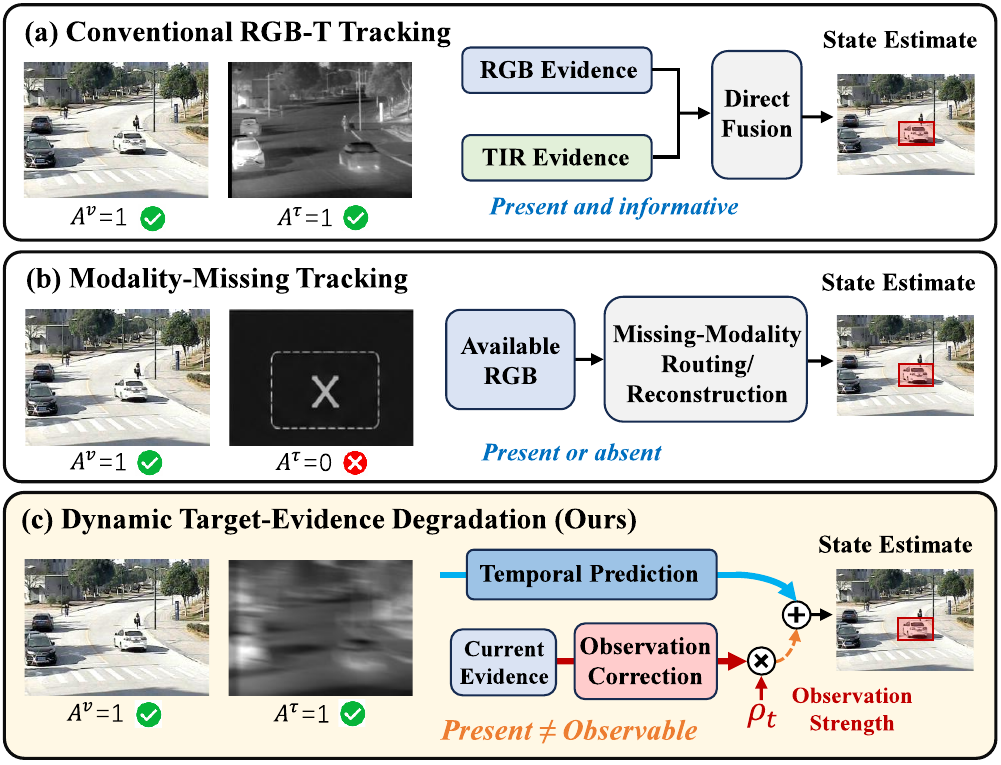}
	\caption{\textbf{Comparison of RGB--T tracking paradigms.}
		Conventional trackers treat available modalities as reliable, whereas modality-missing methods model binary presence or absence.
		We extend this setting to present-but-unreliable observations and use target-evidence observability to regulate their correction of a temporal prediction.}
	\label{fig:paradigm_comparison}
\end{figure}

RGB--thermal (RGB--T) tracking exploits complementary visible and thermal sensing through cross-modal interaction, adaptive fusion, and temporal modeling~\cite{apfnet,cross_modal_distillation,tampt,bimat,Huang_2026_CVPR,Huang_2027_RFVTD},
while modality-missing methods reconstruct absent observations or adapt computation to the available modalities~\cite{cmot,ipl,missingness_prompting,untrack,SCDT}.
Despite their different designs, both paradigms implicitly assume that a delivered modality remains informative.
In practice, blur, low illumination, thermal crossover, frame freezing, or distractors can make target evidence weak, stale, or misleading before a modality disappears, causing trackers that consume such observations at full strength to drift~\cite{rgbt234,lasher,cat,modality_validity}.
We refer to this time-varying degradation of target-state-relevant information as \emph{dynamic target-evidence degradation}, with complete modality absence as its limiting case.
As illustrated in Fig.~\ref{fig:paradigm_comparison}, availability indicates whether an observation is delivered, whereas target-evidence observability indicates how strongly it constrains the target state.

Both gaps stem from the same availability-centric abstraction~\cite{modality_validity,cmot}.
In evaluation, standard benchmarks contain naturally occurring challenges but do not isolate them under controlled degradation conditions~\cite{rgbt234,lasher}, whereas modality-missing protocols primarily model binary modality absence~\cite{ipl,missingness_prompting,SCDT}. This leaves transitions from weakened or misleading evidence to loss and recovery largely uncontrolled.
In inference, existing methods either combine available streams or compensate for absent ones, but do not explicitly regulate how strongly current observations should influence state estimation.
Addressing dynamic target-evidence degradation therefore requires a benchmark that controls evidence evolution and an estimator that tempers observation-induced state updates.

To close the evaluation gap, we introduce the RGB--T Target-Evidence Degradation benchmark (RGBT-TED). Unlike binary modality-missing protocols~\cite{ipl,missingness_prompting}, RGBT-TED models observation failure as temporally structured evidence episodes rather than independent frame-wise corruptions.
These episodes cover degraded, misleading, and missing evidence over controlled degradation lifecycles and are instantiated at aligned severity grades that preserve their temporal anchors and structures.
Applied to RGBT234~\cite{rgbt234} and LasHeR~\cite{lasher}, with the original target trajectories and annotations preserved, the protocol yields RGBT234-TED and LasHeR-TED.

To close the inference gap, we formulate RGB--T tracking as observability-aware state estimation and propose Observability-Tempered State Innovation Diffusion (OTSID), building on reliability-aware multimodal fusion~\cite{qafnet,dgmcnet,after_rgbt}.
A temporal model first predicts the current state from recent tracking history, before token-wise observability estimation identifies RGB--T evidence that is available, current, target-related, and distinctive.
The selected tokens yield an evidence representation describing what the observation contributes and an observation strength determining how strongly it should revise the state.
Rather than diffusing the absolute state, OTSID diffuses the innovation relative to the temporal prediction and separates denoising into temporal-prior and observation-induced terms.
The estimated strength tempers this correction, shifting inference toward temporal dynamics as evidence degrades and toward prior-only prediction when it disappears.

Experiments show that degradation robustness differs from Standard and hard-modality-missing performance. 
Under \emph{Extreme} degradation, OTSID retains 95.2\% and 96.2\% of its Standard success rate on RGBT234-TED and LasHeR-TED, respectively. 
Even without degradation augmentation, it outperforms all degradation-trained baselines, indicating that its robustness stems from observability-tempered inference rather than matched training.

Our contributions are as follows:
\begin{itemize}
	
	\item We introduce \emph{dynamic target-evidence degradation} and construct RGBT-TED, an episode-based benchmark that extends evaluation beyond binary modality absence to degraded, misleading, and missing evidence under severity-aligned degradation lifecycles.
	
	\item We propose OTSID, which derives evidence content and strength from token-wise cross-modal observability and tempers observation-induced correction in state innovation diffusion.
	
	\item Systematic evaluations show that degradation robustness is distinct from Standard performance and performance under hard modality missingness, and stems primarily from the proposed inference structure rather than degradation augmentation alone.
\end{itemize}

\section{Related Work}

\subsection{RGB--T Tracking under Incomplete Observations}

Modern RGB--T trackers build on strong single-modality backbones~\cite{ostrack} and exploit cross-modal complementarity through prompt- or adapter-based tuning~\cite{vipt,sdstrack,manet_hdl,bimat}, feature interaction and fusion~\cite{tbsi,ainet,querytrack}, alignment and metric learning~\cite{cmr,rcdl}, distillation~\cite{cross_modal_distillation,ckd}, and temporal modeling~\cite{tampt,stmt,dsmn_rgbt,mmstc_rgbt}.
Quality-aware fusion reweights modalities by reliability~\cite{qstnet,dgmcnet,after_rgbt}, but cannot determine whether all available streams still provide useful target evidence.
Modality-missing methods reconstruct absent features~\cite{ipl}, encode availability with prompts~\cite{missingness_prompting}, support arbitrary modality combinations~\cite{untrack}, or recover missing content through conditional denoising~\cite{SCDT}.
These binary settings cannot represent partially informative observations; existing benchmarks and missing-modality protocols also leave transitions from degraded or misleading evidence to missingness and recovery uncontrolled~\cite{rgbt234,lasher,ipl}.

\subsection{Reliability-Aware and Diffusion-Based Tracking}

Tracking reliability is commonly addressed through template updating~\cite{ltmu}, distractor handling and candidate association~\cite{keeptrack,siamcda}, or uncertainty-aware memory~\cite{unctrack}, which regulate auxiliary decisions rather than state-correction strength.
Classical Bayesian state estimation regulates observation correction through an innovation gain based on process and observation noise models~\cite{sarkka_bayesian_filtering}.
Diffusion-based trackers recover target boxes or state sequences through feature-conditioned denoising~\cite{diffusiontrack,dstrack}, while others denoise modality features~\cite{SCDT} or decode states autoregressively~\cite{autotrack}.
Despite these different representation levels, they do not explicitly model state innovation relative to a temporal prediction or regulate observation-induced correction.
Representative RGB--T trackers focus on cross-modal interaction, adaptive fusion, or temporal modeling~\cite{tbsi,sttrack,cadtrack}; OTSID instead diffuses temporal-relative state innovation and tempers observation correction using learned observability.

\begin{figure*}[ht]
	\centering
	\includegraphics[width=0.98\linewidth]{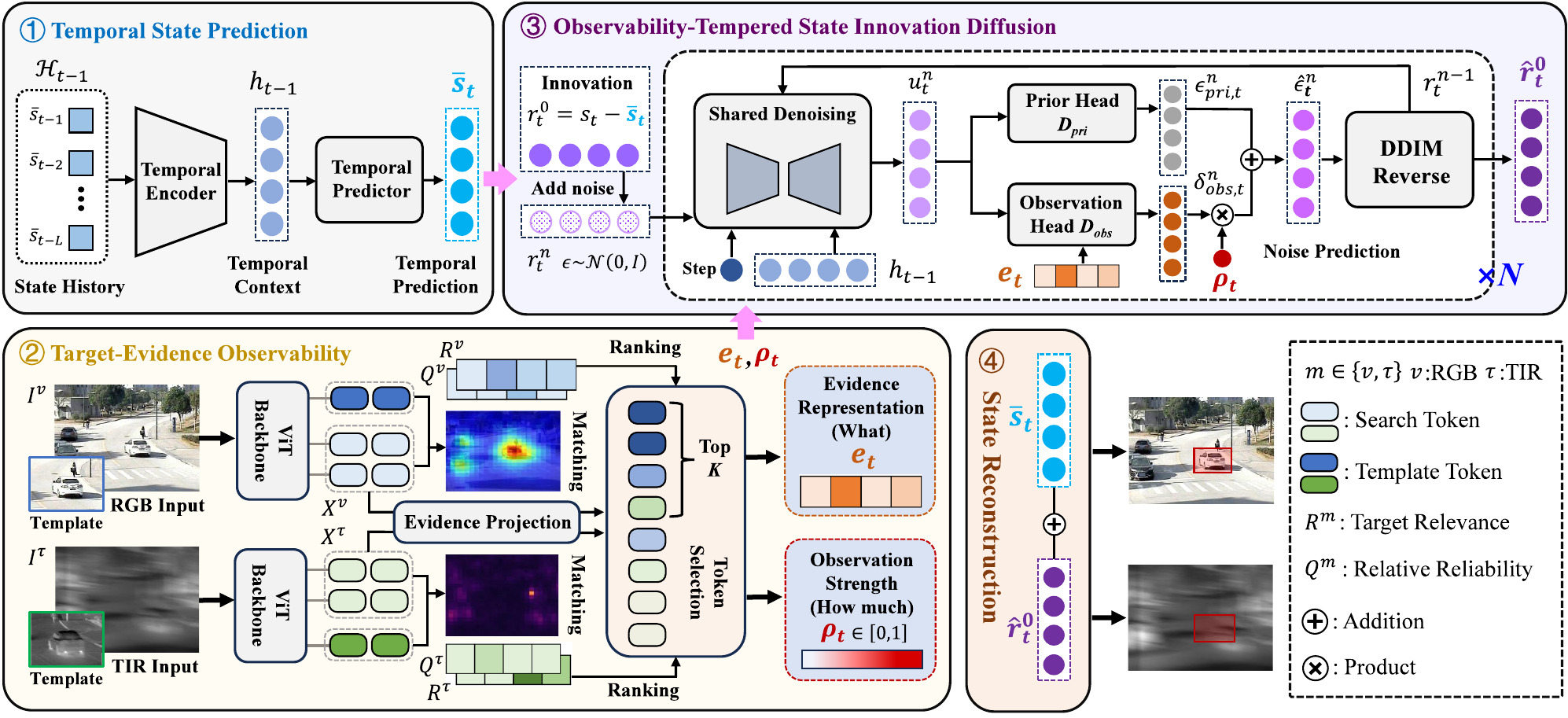}
	\caption{
		\textbf{Overview of OTSID.}
		(1) State history predicts the temporal prior $\bar{s}_t$.
		(2) Cross-modal observability selects the top-$K$ tokens to construct
		evidence $e_t$ and observation strength $\rho_t$.
		(3) Observability-tempered DDIM recovers the state innovation
		$\widehat{r}_t^0$.
		(4) The target state is reconstructed as
		$\widehat{s}_t=\bar{s}_t+\widehat{r}_t^0$.
	}
	\label{fig:framework}
\end{figure*}

\section{Target-Evidence Degradation Benchmark}
\label{sec:benchmark}

Existing modality-missing protocols primarily characterize observation failure through binary modality availability~\cite{ipl,missingness_prompting,untrack,cmot}.
RGBT-TED instead enables controlled evaluation of trackers under \emph{dynamic target-evidence degradation} by explicitly modeling its temporal evolution and severity, while preserving the underlying tracking task.

\noindent\textbf{Evidence conditions and temporal lifecycle.}
We classify observation degradations by their effects on target evidence rather than physical causes.
RGBT-TED considers three abnormal conditions: \emph{degraded}, where target-consistent evidence becomes weaker or less distinctive; \emph{misleading}, where plausible evidence is stale or inconsistent with the current target state; and \emph{missing}, where no usable target evidence remains.
Episode templates specify the conditions and their transitions within a shared lifecycle:
\emph{Normal} $\rightarrow$ \emph{Onset} $\rightarrow$
\emph{Persistence} $\rightarrow$ \emph{Recovery} $\rightarrow$
\emph{Normal}.
Here, \emph{Normal} denotes observations without benchmark-induced degradation; \emph{Onset} introduces the configured degradation; \emph{Persistence} maintains or evolves the designated conditions; and \emph{Recovery} progressively or intermittently restores valid evidence before returning to \emph{Normal}.
Episodes begin after initialization, ensuring all trackers receive the same unmodified first-frame template.

\noindent\textbf{Severity-controlled construction.}
We use \emph{Standard} as the unmodified reference setting and define four progressively stronger degradation grades: \emph{Mild}, \emph{Moderate}, \emph{Severe}, and \emph{Extreme}. Grade-specific variants are derived from the same base episode and preserve its affected modalities, evidence-condition template, degradation operators, and random seed. Both operator strength and exposure duration increase with severity, jointly controlling how strongly and for how long target evidence is degraded.

\noindent\textbf{Task-preserving instantiation.}
We instantiate the protocol on RGBT234~\cite{rgbt234} and LasHeR~\cite{lasher}, yielding RGBT234-TED and LasHeR-TED. 
For each degradation grade $\ell$, only the observations are transformed,
while the ground-truth box $B_t$ remains unchanged:
\begin{equation}
	(I_t^v,I_t^\tau,B_t)
	\rightarrow
	(\widetilde I_t^{v,\ell},
	\widetilde I_t^{\tau,\ell},
	B_t),
	\label{eq:ted_instantiation}
\end{equation}
so the original target trajectories and annotations remain unchanged. Modality-specific operators, episode templates, lifecycle construction, severity configurations, and benchmark statistics are provided in Supp.~A.

\section{Method}
\label{sec:method}

Fig.~\ref{fig:framework} presents Observability-Tempered State Innovation Diffusion (OTSID).
A temporal model first predicts the target state from recent tracking history, after which token-wise cross-modal observability constructs an evidence representation $e_t$ and observation strength $\rho_t$.
OTSID then diffuses the state innovation around the temporal prediction and uses $\rho_t$ to temper the evidence-conditioned correction.

\subsection{Observability-Aware Predict--Correct Formulation}
\label{sec:problem}

Given a synchronized RGB--T sequence $\mathcal X_{1:T}=\{(I_t^v,I_t^\tau)\}_{t=1}^{T}$ and the first-frame annotation, tracking estimates the state $s_t=(c_{x,t},c_{y,t},\log w_t,\log h_t)\in\mathbb R^4$.
Let $\widetilde o_t=(\widetilde I_t^v,\widetilde I_t^\tau)$ denote the delivered observations and $A_t^m\in\{0,1\}$ the availability of modality $m\in\{v,\tau\}$.
Availability specifies only whether a stream delivers an observation, whereas its target evidence may still be degraded, misleading, or missing.

Under standard Bayesian filtering assumptions~\cite{sarkka_bayesian_filtering},
the filtering posterior admits the predict--correct factorization
\begin{equation}
	p(s_t\mid\widetilde o_{1:t},s_1)
	\propto
	p(\widetilde o_t\mid s_t)\,
	p(s_t\mid\widetilde o_{1:t-1},s_1).
	\label{eq:predict_correct}
\end{equation}
A temporal encoder maps the recent predicted-state history $\mathcal H_{t-1}$ to context $h_{t-1}$, from which a predictor obtains the temporal state $\bar s_t$.
Search regions are centered on $\bar s_t$ before evidence extraction, ensuring that temporal prediction precedes observation-induced correction.

\subsection{Observability and Evidence Construction}
\label{sec:observability}

Because degradation can vary spatially and across modalities, we estimate observability at the token level rather than assigning a single reliability score to each modality.
Modality-specific encoders extract search tokens $X_t^m=\{x_{t,i}^m\}_{i=1}^{N}$ and first-frame template tokens $\mathcal Z^m=\{z_j^m\}_{j=1}^{N_Z}$.
Unavailable modalities are assigned zero observability and omitted from evidence construction.

We define the observability of search token $i$ in modality $m$ as
\begin{equation}
	O_{t,i}^m
	=
	A_t^m\,C_t^m\,R_{t,i}^m\,Q_{t,i}^m,
	\label{eq:evidence_observability}
\end{equation}
where $A_t^m$ denotes modality availability, $C_t^m$ repetition-based temporal validity, $R_{t,i}^m$ target relevance, and $Q_{t,i}^m$ relative response reliability.
For an available modality with a previous delivered observation $\pi_t^m=\max\{k<t\mid A_k^m=1\}$, we compute $C_t^m=\sigma((d_t^m-b_C^m)/\tau_C^m)$, where $d_t^m=\|\psi_m(\widetilde I_t^m)-\psi_m(\widetilde I_{\pi_t^m}^m)\|_1/D_m$.
The first delivered observation is assigned $C_t^m=1$, whereas unavailable modalities are assigned $C_t^m=0$.
This factor is only a near-repetition cue for frozen or replayed observations, whereas target-specific evidence quality is determined by $R_{t,i}^m$ and $Q_{t,i}^m$.

\noindent\textbf{Target relevance.}
We first determine whether each search token matches the target represented by the first-frame template.
For search token $x_{t,i}^m$, we compute its affinity with the same-modality template tokens and aggregate the responses using attention:
\begin{equation}
	\begin{aligned}
		\kappa_{t,ij}^m
		&=
		\cos\!\left(W_q^m x_{t,i}^m,W_k^m z_j^m\right),\\
		\alpha_{t,ij}^m
		&=
		\operatorname{softmax}_{j}\!\left(\kappa_{t,ij}^m/\tau_a\right),\\
		a_{t,i}^m
		&=
		\sum_{j=1}^{N_Z}\alpha_{t,ij}^m\kappa_{t,ij}^m.
	\end{aligned}
	\label{eq:template_affinity}
\end{equation}
We map the affinity to absolute target relevance:
\begin{equation}
	R_{t,i}^m
	=
	\sigma\!\left(
	\frac{a_{t,i}^m-b_R^m}{\tau_R^m}
	\right).
	\label{eq:target_relevance}
\end{equation}

\noindent\textbf{Relative response reliability.}
High target affinity alone may be unreliable because distractors can produce similarly strong responses.
We therefore compare each token with non-local competitors while excluding its spatial neighborhood to avoid treating adjacent target tokens as distractors.
Let $\mathcal C(i)$ denote the resulting competitor set, and define
\begin{align}
	\bar a_{t,i}^m
	&=
	\tau_c
	\log\!\left[
	\frac{1}{|\mathcal C(i)|}
	\sum_{k\in\mathcal C(i)}
	\exp\!\left(
	\frac{a_{t,k}^m}{\tau_c}
	\right)
	\right],\\
	Q_{t,i}^m
	&=
	\sigma\!\left(
	\frac{a_{t,i}^m-\bar a_{t,i}^m}{\tau_Q^m}
	\right).
	\label{eq:relative_reliability}
\end{align}
Thus, $R_{t,i}^m$ measures absolute resemblance to the target, whereas $Q_{t,i}^m$ measures whether that response is distinctive relative to non-local competitors.

\noindent\textbf{Evidence content and observation strength.}
Each search token is projected with its spatial encoding $p_i$ into a shared evidence space as $v_{t,i}^m=P_m[x_{t,i}^m;p_i]$.
We jointly select the $K$ tokens with the highest observability scores from the delivered modalities and denote the resulting set by $\Omega_t$.
From the same token set, we derive
\begin{align}
	\rho_t
	&=
	\frac{1}{K}
	\sum_{(m,i)\in\Omega_t}
	O_{t,i}^m,
	\label{eq:observation_strength}\\
	e_t
	&=
	\frac{
		\sum_{(m,i)\in\Omega_t}
		O_{t,i}^m v_{t,i}^m
	}{
		\sum_{(m,i)\in\Omega_t}
		O_{t,i}^m+\varepsilon
	}.
	\label{eq:evidence_representation}
\end{align}
The evidence representation $e_t$ summarizes the selected observation content, whereas $\rho_t\in[0,1]$ controls how strongly it revises the temporal prediction.
Because $O_{t,i}^m$ is not normalized across search tokens or modalities, $\rho_t$ preserves the magnitude of the selected observability scores and can approach zero even though Top-$K$ selects $K$ tokens.
When neither modality is delivered, we directly set $(e_t,\rho_t)=(\mathbf 0,0)$; otherwise, weak evidence progressively shifts inference toward the history-conditioned branch as $\rho_t$ decreases.

\subsection{Observability-Tempered State Innovation Diffusion}
\label{sec:state_diffusion}

Rather than diffusing the absolute state, OTSID models the innovation
relative to the temporal prediction:
\begin{equation}
	r_t^0
	=
	s_t-\bar s_t,
	\qquad
	s_t
	=
	\bar s_t+r_t^0.
	\label{eq:state_innovation}
\end{equation}
This parameterization preserves the temporal prediction in $\bar s_t$
and isolates the innovation through which current evidence corrects it.
During training,
$r_t^0=s_t^{\mathrm{gt}}-\bar s_t$;
at inference, the innovation is recovered through reverse diffusion.
The training history is populated by predicted states to match the
recursive inference regime.

Following the standard DDPM formulation~\cite{ddpm}, the noisy innovation at diffusion step $n$ is
\begin{equation}
	r_t^n
	=
	\sqrt{\bar\alpha_n}\,r_t^0
	+
	\sqrt{1-\bar\alpha_n}\,\epsilon,
	\qquad
	\epsilon\sim\mathcal N(\mathbf 0,\mathbf I),
	\label{eq:forward_diffusion}
\end{equation}
where
$\alpha_n=1-\beta_n$ and
$\bar\alpha_n=\prod_{k=1}^{n}\alpha_k$.
A shared backbone jointly encodes the noisy innovation, step, and context:
\begin{equation}
	u_t^n
	=
	F_\theta
	\left(
	r_t^n,\gamma(n),h_{t-1}
	\right).
	\label{eq:denoise_backbone}
\end{equation}

The denoiser separates a temporal-prior term from an
observation-induced correction:
\begin{align}
	\epsilon_{\mathrm{pri},t}^n
	&=
	D_{\mathrm{pri}}(u_t^n), \\
	\delta_{\mathrm{obs},t}^n
	&=
	D_{\mathrm{obs}}
	\left(
	u_t^n,\phi_e(e_t)
	\right), \\
	\widehat\epsilon_t^n
	&=
	\epsilon_{\mathrm{pri},t}^n
	+
	\rho_t\,\delta_{\mathrm{obs},t}^n.
	\label{eq:tempered_denoising}
\end{align}
Here, $e_t$ determines what the observations contribute and $\rho_t$ how strongly they revise the temporal prediction. 
As $\rho_t$ decreases, the observation-induced correction is attenuated and vanishes at $\rho_t=0$, shifting denoising entirely to the history-conditioned branch.
When observable evidence returns, the correction is reintroduced according to $\rho_t$.

This decomposition is structurally consistent with a tempered
predict--correct update: the temporal-prior term models the
history-conditioned innovation prior, while $\rho_t$ scales the
observation-induced correction as an observability-derived correction
coefficient rather than a feature-fusion weight. A deterministic DDIM
reverse trajectory~\cite{ddim} with $\eta=0$ and fixed noise initialization recovers
$\widehat r_t^0$, after which
\begin{equation}
	\widehat s_t
	=
	\bar s_t+\widehat r_t^0,
	\qquad
	\mathcal H_t
	=
	\operatorname{Update}
	\left(
	\mathcal H_{t-1},\widehat s_t
	\right).
	\label{eq:state_recovery}
\end{equation}
Inference uses only the delivered observations and predicted-state
history, without benchmark or degradation metadata.

\subsection{Learning Objective}
\label{sec:objective}

We jointly optimize target relevance, innovation denoising, and state localization.
Target relevance is supervised by projecting the ground-truth target region onto the search-token grid.
Because relevance supervision is invalid when the current target location is not visually supported, a training-time validity mask $V_t^m\in\{0,1\}$ excludes stale and evidence-free observations from $\mathcal L_R$ while retaining degraded and distractor-affected samples:
\begin{equation}
	\mathcal L_R
	=
	\frac{
		\sum_{m\in\{v,\tau\}}
		A_t^m V_t^m
		\sum_{i=1}^{N}
		\operatorname{FL}\!\left(R_{t,i}^m,Y_{t,i}\right)
	}{
		N
		\sum_{m\in\{v,\tau\}}
		A_t^m V_t^m
		+\varepsilon
	}.
	\label{eq:relevance_loss}
\end{equation}
Here, $\operatorname{FL}$ denotes focal loss~\cite{focal_loss}, and
$Y_{t,i}$ is the token-level target label.
The validity mask is generated only by the training augmentation pipeline and is never used during inference.

The denoiser is trained using the standard DDPM noise-prediction
objective~\cite{ddpm}
\begin{equation}
	\mathcal L_{\mathrm{diff}}
	=
	\mathbb E_{t,n,\epsilon}
	\left[
	\left\|
	\epsilon-\widehat\epsilon_t^n
	\right\|_2^2
	\right].
	\label{eq:diffusion_loss}
\end{equation}
The noise-free innovation reconstructed from $r_t^n$ and $\widehat\epsilon_t^n$ yields $\widehat s_t$, which is supervised using an $\ell_1$ state loss and a GIoU box loss~\cite{giou}, jointly denoted by $\mathcal L_{\mathrm{state}}$.
Training further employs target-evidence degradation augmentation and modality dropping.
Observation-conditioning dropout sets $(e_t,\rho_t)=(\mathbf 0,0)$ for a subset of samples, directly supervising the observation-free branch under prior-only inference.
The overall objective is
\begin{equation}
	\mathcal L
	=
	\mathcal L_{\mathrm{diff}}
	+
	\lambda_{\mathrm{state}}
	\mathcal L_{\mathrm{state}}
	+
	\lambda_R
	\mathcal L_R.
	\label{eq:overall_loss}
\end{equation}
Only target relevance is directly supervised; $Q_{t,i}^m$, $O_{t,i}^m$, and $\rho_t$ are learned through denoising and localization.

\newcommand{\stdres}[2]{%
	\ensuremath{#1\,/\,#2}%
}

\newcommand{\degresult}[4]{%
	\ensuremath{%
		#1_{\scriptscriptstyle\downarrow #3}
		\,/\,
		#2_{\scriptscriptstyle\downarrow #4}
	}%
}

\newcommand{\gainresult}[4]{%
	\ensuremath{%
		#1_{\scriptscriptstyle\uparrow #3}
		\,/\,
		#2_{\scriptscriptstyle\uparrow #4}
	}%
}

\newcommand{\mixresult}[4]{%
	#1$_{\scriptscriptstyle\downarrow #3}$ / #2$_{\scriptscriptstyle\uparrow #4}$%
}

\newcommand{\stdbestres}[2]{%
	\ensuremath{\mathbf{#1}\,/\,\mathbf{#2}}%
}

\newcommand{\degbestres}[4]{%
	\ensuremath{%
		\mathbf{#1}_{\scriptscriptstyle\downarrow #3}
		\,/\,
		\mathbf{#2}_{\scriptscriptstyle\downarrow #4}
	}%
}

\newcommand{\gainbestres}[4]{%
	\ensuremath{%
		\mathbf{#1}_{\scriptscriptstyle\uparrow #3}
		\,/\,
		\mathbf{#2}_{\scriptscriptstyle\uparrow #4}
	}%
}

\newcommand{\stdsecondres}[2]{%
	\ensuremath{\underline{#1}\,/\,\underline{#2}}%
}

\newcommand{\degsecondres}[4]{%
	\ensuremath{%
		\underline{#1}_{\scriptscriptstyle\downarrow #3}
		\,/\,
		\underline{#2}_{\scriptscriptstyle\downarrow #4}
	}%
}

\begin{table*}[t]
	\centering
	\setlength{\tabcolsep}{0.8mm}
	\renewcommand{\arraystretch}{1.08}
	\begin{tabular*}{0.98\textwidth}{
			@{\extracolsep{\fill}}lllllll@{}
		}
		\toprule
		
		\multirow{2}{*}{\textbf{Method}}
		& \multirow{2}{*}{\textbf{Pub.}}
		& \multicolumn{1}{c}{\textbf{LasHeR}}
		& \multicolumn{4}{c}{\textbf{LasHeR-TED}} \\
		\cmidrule(r){3-3}
		\cmidrule(l){4-7}
		&
		& \multicolumn{1}{c}{\textbf{Std.}}
		& \multicolumn{1}{c}{\textbf{Mild}}
		& \multicolumn{1}{c}{\textbf{Mod.}}
		& \multicolumn{1}{c}{\textbf{Sev.}}
		& \multicolumn{1}{c}{\textbf{Ext.}} \\
		\midrule
		
		ViPT
		& CVPR'23
		& \stdres{65.1}{52.5}
		& \degresult{59.7}{48.7}{5.4}{3.8}
		& \degresult{58.1}{47.3}{7.0}{5.2}
		& \degresult{56.4}{46.1}{8.7}{6.4}
		& \degresult{51.5}{42.5}{13.6}{10.0} \\
		
		TBSI
		& CVPR'23
		& \stdres{69.2}{55.6}
		& \degresult{66.1}{53.5}{3.1}{2.1}
		& \degresult{64.8}{52.3}{4.4}{3.3}
		& \degresult{64.0}{51.8}{5.2}{3.8}
		& \degresult{61.6}{50.1}{7.6}{5.5} \\
		
		UnTrack
		& CVPR'24
		& \stdres{64.6}{51.3}
		& \degresult{57.2}{46.8}{7.4}{4.5}
		& \degresult{56.1}{45.9}{8.5}{5.4}
		& \degresult{53.9}{44.4}{10.7}{6.9}
		& \degresult{50.3}{41.8}{14.3}{9.5} \\
		
		CKD
		& MM'24
		& \stdres{73.2}{58.1}
		& \degresult{69.4}{56.0}{3.8}{2.1}
		& \degresult{68.7}{55.2}{4.5}{2.9}
		& \degresult{67.6}{54.5}{5.6}{3.6}
		& \degresult{66.5}{53.8}{6.7}{4.3} \\
		
		SDSTrack
		& CVPR'24
		& \stdres{66.5}{53.1}
		& \degresult{63.4}{51.2}{3.1}{1.9}
		& \degresult{63.1}{50.8}{3.4}{2.3}
		& \degresult{61.4}{49.7}{5.1}{3.4}
		& \degresult{58.3}{47.4}{8.2}{5.7} \\
		
		AINet
		& AAAI'25
		& \stdres{74.2}{59.1}
		& \degresult{69.1}{55.8}{5.1}{3.3}
		& \degresult{68.3}{55.2}{5.9}{3.9}
		& \degresult{67.5}{54.5}{6.7}{4.6}
		& \degresult{64.2}{52.0}{10.0}{7.1} \\
		
		STTrack
		& AAAI'25
		& \stdres{76.0}{60.3}
		& \degresult{71.0}{56.9}{5.0}{3.4}
		& \degresult{71.0}{56.8}{5.0}{3.5}
		& \degresult{68.3}{54.8}{7.7}{5.5}
		& \degresult{66.0}{53.2}{10.0}{7.1} \\
		
		CADTrack
		& AAAI'26
		& \stdres{75.8}{60.2}
		& \degresult{73.4}{58.7}{2.4}{1.5}
		& \degresult{72.2}{57.8}{3.6}{2.4}
		& \degresult{70.9}{56.7}{4.9}{3.5}
		& \degresult{69.2}{55.5}{6.6}{4.7} \\
		
		\midrule
		
		IPL
		& IJCV'25
		& \stdres{69.4}{55.3}
		& \degresult{65.1}{52.6}{4.3}{2.7}
		& \degresult{63.5}{51.4}{5.9}{3.9}
		& \degresult{62.3}{50.4}{7.1}{4.9}
		& \degresult{59.4}{48.2}{10.0}{7.1} \\
		
		SCDT$^{\dagger}$
		& CVPR'26
		& \stdres{75.4}{59.0}
		& \degresult{66.3}{53.8}{9.1}{5.2}
		& \degresult{61.4}{50.8}{14.0}{8.2}
		& \degresult{60.6}{49.9}{14.8}{9.1}
		& \degresult{57.4}{47.9}{18.0}{11.1} \\
		
		\midrule
		
		\textbf{OTSID}
		& Ours
		& \stdbestres{76.2}{61.1}
		& \gainbestres{77.3}{62.1}{1.1}{1.0}
		& \gainbestres{76.6}{61.5}{0.4}{0.4}
		& \degbestres{75.9}{60.9}{0.3}{0.2}
		& \degbestres{72.9}{58.8}{3.3}{2.3} \\
		
		\bottomrule
	\end{tabular*}
	
	\caption{
		Comparison on LasHeR and LasHeR-TED. Results are reported as PR/SR
		(\%, $\uparrow$), with subscripts indicating changes from Standard.
		% Best results are highlighted in bold.
		$^{\dagger}$ SCDT is re-implemented without official code or checkpoints;
		its results are for reference only.
	}
	\label{tab:main_ted_results}
\end{table*}

\begin{table*}[t]
	\centering
	\setlength{\tabcolsep}{3pt}
	\renewcommand{\arraystretch}{1.08}
	\begin{tabular*}{0.98\textwidth}{
			@{\extracolsep{\fill}}llcccccc@{}
		}
		\toprule
		\multirow{2}{*}{\textbf{Method}}
		& \multirow{2}{*}{\textbf{Pub.}}
		& \multicolumn{3}{c}{\textbf{Original Training}}
		& \multicolumn{3}{c}{\textbf{Degradation-Augmented Training}} \\
		\cmidrule(r){3-5}
		\cmidrule(l){6-8}
		&
		& \textbf{Std.}
		& \textbf{Mod.}
		& \textbf{Ext.}
		& \textbf{Std.}
		& \textbf{Mod.}
		& \textbf{Ext.} \\
		\midrule
		
		ViPT
		& CVPR'23
		& 65.1/52.5
		& 58.1/47.3
		& 51.5/42.5
		& 62.4/51.1
		& 57.4/47.1
		& 52.7/43.6 \\
		
		CADTrack
		& AAAI'26
		& 75.8/60.2
		& 72.2/57.8
		& 69.2/55.5
		& 76.2/\textbf{62.0}
		& 70.1/56.3
		& 67.6/54.7 \\
		
		\midrule
		
		IPL$^{\ddagger}$
		& IJCV'25
		& 69.4/55.3
		& 63.5/51.4
		& 59.4/48.2
		& 69.7/56.3
		& 65.7/53.2
		& 63.5/51.7 \\
		
		SCDT$^{\dagger, \ddagger}$
		& CVPR'26
		& 75.4/59.0
		& 61.4/50.8
		& 57.4/47.9
		& \textbf{76.9}/61.1
		& 66.5/54.5
		& 62.4/51.7 \\
		
		\midrule
		
		\textbf{OTSID}
		& Ours
		& \textbf{76.5/61.9}
		& \textbf{75.8/60.3}
		& \textbf{71.2/57.7}
		& 76.2/61.1
		& \textbf{76.6/61.5}
		& \textbf{72.9/58.8} \\
		
		\bottomrule
	\end{tabular*}
	
	\caption{
		Effect of degradation augmentation on representative RGB--T trackers
		on LasHeR-TED. Results are PR/SR (\%, $\uparrow$).
		$^{\dagger}$ SCDT is reported for reference only.
		$^{\ddagger}$ IPL and SCDT retain their original modality-missing
		training strategies.
	}
	\label{tab:ted_training}
\end{table*}

\begin{table}[t]
	\centering
	\setlength{\tabcolsep}{0.8mm}
	\renewcommand{\arraystretch}{1.05}
	\begin{tabular}{@{}llcccc@{}}
		\toprule
		\multirow{2}{*}{\textbf{Method}}
		& \multirow{2}{*}{\textbf{Pub.}}
		& \multicolumn{2}{c}{\textbf{RGBT234-Miss}}
		& \multicolumn{2}{c}{\textbf{LasHeR245-Miss}} \\
		\cmidrule(r){3-4}
		\cmidrule(l){5-6}
		&
		& \textbf{PR}
		& \textbf{SR}
		& \textbf{PR}
		& \textbf{SR} \\
		\midrule
		
		% SDSTrack
		% & CVPR'24
		% & 67.0
		% & 48.8
		% & 52.5
		% & 43.1 \\
		
		IPL
		& IJCV'25
		& 82.0
		& 59.4
		& 61.7
		& 46.4 \\
		
		SCDT
		& CVPR'26
		& \textbf{88.1}
		& \textbf{64.3}
		& \underline{69.3}
		& \underline{54.4} \\
		
		\midrule
		
		\textbf{OTSID}
		& Ours
		& \underline{87.2}
		& \underline{63.7}
		& \textbf{70.3}
		& \textbf{55.0} \\
		
		\bottomrule
	\end{tabular}
	
	\caption{
		Comparison on hard modality-missing RGB--T tracking benchmarks.
		Results are reported as PR/SR (\%, $\uparrow$).
	}
	\label{tab:missing_results}
\end{table}

\section{Experiments}

\subsection{Experimental Setup}

\subsubsection{Datasets and Evaluation Metrics.}

We evaluate OTSID on RGBT234~\cite{rgbt234} and LasHeR~\cite{lasher}, their target-evidence degradation variants RGBT234-TED and LasHeR-TED, and the hard modality-missing benchmarks RGBT234-Miss and LasHeR245-Miss~\cite{ipl}.
We report PR and SR on Standard and four degradation grades, with original target trajectories and annotations preserved.

\subsubsection{Implementation Details.}

OTSID is implemented in PyTorch with two independently parameterized ViT-B/16 encoders initialized from OSTrack~\cite{ostrack}, using $128\times128$ templates and $256\times256$ search images.
We retain the top $K=32$ observable cross-modal tokens and use the latest $L=8$ predicted states as temporal context.
The model is trained on the LasHeR training split for 60 epochs with AdamW, a batch size of 32, target-evidence degradation augmentation, modality dropping, and observation-conditioning dropout.
Learning rates are $1\times10^{-5}$ for the encoders and $1\times10^{-4}$ for the remaining modules.
Inference uses a four-step deterministic DDIM trajectory with $\eta=0$ and fixed Gaussian initialization to recover the state innovation without benchmark or degradation metadata.
Further implementation details are provided in Supp.~B.

\subsubsection{Compared Methods.}

We compare OTSID with representative modality-complete RGB--T trackers, including ViPT~\cite{vipt}, TBSI~\cite{tbsi}, SDSTrack~\cite{sdstrack}, CKD~\cite{ckd}, AINet~\cite{ainet}, STTrack~\cite{sttrack}, and CADTrack~\cite{cadtrack}.
We also include the modality-flexible UnTrack~\cite{untrack} and the modality-missing trackers IPL~\cite{ipl} and SCDT~\cite{SCDT}.
Unless otherwise stated, comparisons and rankings are based on official implementations and checkpoints.

\begin{table*}[t]
	\centering
	\setlength{\tabcolsep}{3pt}
	
	\newcommand{\dropres}[4]{%
		#1_{\downarrow #3}/#2_{\downarrow #4}%
	}
	\newcommand{\gainres}[4]{%
		#1_{\uparrow #3}/#2_{\uparrow #4}%
	}
	
	\begin{tabular*}{0.98\textwidth}{
			@{\extracolsep{\fill}}llccc@{}
		}
		\toprule
		\textbf{Group}
		& \textbf{Variant}
		& \textbf{Std.}
		& \textbf{Mod.}
		& \textbf{Ext.} \\
		\midrule
		
		\multicolumn{2}{l}{\textbf{Full OTSID}}
		& \textbf{76.2/61.1}
		& \textbf{76.6/61.5}
		& \textbf{72.9/58.8} \\
		
		\midrule
		
		\multirow{3}{*}{%
			\shortstack[l]{A.\\Observability}%
		}
		& w/o $C$: $O=A\!\cdot\!R\!\cdot\!Q$
		& $\gainres{76.3}{61.2}{0.1}{0.1}$
		& $\dropres{75.7}{60.7}{0.9}{0.8}$
		& $\dropres{71.1}{57.2}{1.8}{1.6}$ \\
		
		& w/o $Q$: $O=A\!\cdot\!C\!\cdot\!R$
		& $76.3_{\uparrow 0.1}/60.7_{\downarrow 0.4}$
		& $\dropres{74.9}{59.6}{1.7}{1.9}$
		& $\dropres{70.6}{56.1}{2.3}{2.7}$ \\
		
		& w/o $R^{\dagger}$: $O=A\!\cdot\!C\!\cdot\!Q$
		& $\dropres{73.9}{58.9}{2.3}{2.2}$
		& $\dropres{71.0}{57.4}{5.6}{4.1}$
		& $\dropres{66.8}{53.6}{6.1}{5.2}$ \\
		
		\midrule
		
		\multirow{4}{*}{%
			\shortstack[l]{B.\\Inference}%
		}
		& Direct regression of $r_t^0$
		& $76.5_{\uparrow 0.3}/61.0_{\downarrow 0.1}$
		& $\dropres{75.4}{60.7}{1.2}{0.8}$
		& $\dropres{70.9}{57.3}{2.0}{1.5}$ \\
		
		& Absolute-state diffusion
		& $\dropres{75.4}{60.8}{0.8}{0.3}$
		& $\dropres{74.3}{59.4}{2.3}{2.1}$
		& $\dropres{70.2}{56.0}{2.7}{2.8}$ \\
		
		& Previous-state prior: $\bar{s}_t=s_{t-1}$
		& $\dropres{76.0}{60.4}{0.2}{0.7}$
		& $\dropres{73.4}{59.0}{3.2}{2.5}$
		& $\dropres{67.3}{54.2}{5.6}{4.6}$ \\
		
		& w/o tempering: $\rho_t=1$
		& $\gainres{76.4}{61.4}{0.2}{0.3}$
		& $\dropres{75.1}{60.2}{1.5}{1.3}$
		& $\dropres{69.1}{55.4}{3.8}{3.4}$ \\
		
		\bottomrule
	\end{tabular*}
	
	\caption{
		Ablation on LasHeR-TED. Results are PR/SR (\%, $\uparrow$), with subscripts denoting changes from full OTSID under the same setting.
		$^{\dagger}$ Removing $R$ also removes $\mathcal{L}_R$.
	}
	\label{tab:ablation_main}
\end{table*}

\subsection{Robustness under Target-Evidence Degradation}

\begin{figure}[t]
	\centering
	\includegraphics[width=0.98\linewidth]{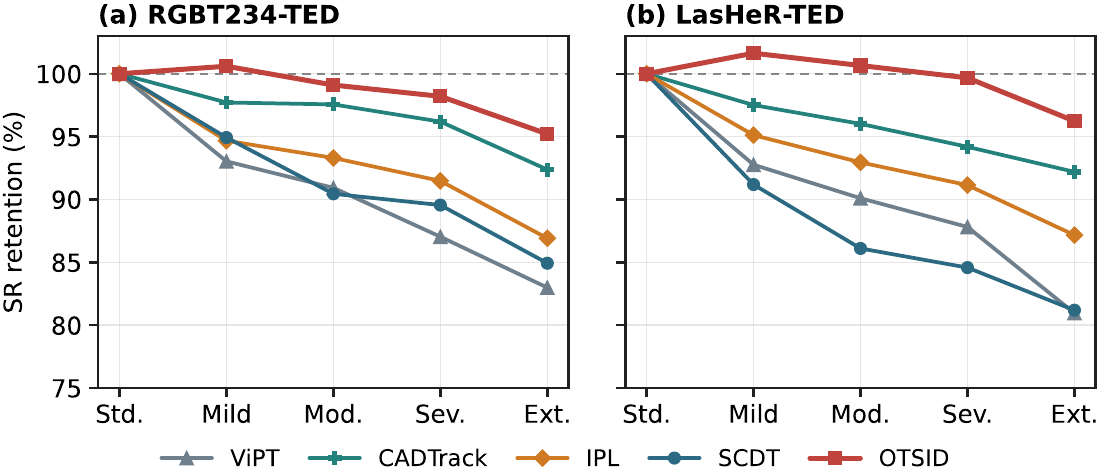}
	\caption{SR retention under graded degradation on RGBT234-TED and LasHeR-TED, with SCDT for reference.}
	\label{fig:severity_robustness}
\end{figure}

\noindent\textbf{Main results.}
Table~\ref{tab:main_ted_results} shows that most trackers deteriorate as degradation strengthens, revealing robustness differences not reflected by their Standard performance.
On LasHeR-TED, OTSID ranks first in all eight degraded PR/SR comparisons among methods evaluated from official releases.
Under \emph{Extreme}, it achieves 72.9/58.8, outperforming the strongest official baseline by 3.7/3.3 points.
Fig.~\ref{fig:severity_robustness} further shows that OTSID retains 96.2\% of its Standard SR, confirming that its advantage arises from degradation robustness rather than higher Standard accuracy.
RGBT234-TED shows the same trend; results are provided in Supp.~C1.

\noindent\textbf{Architecture versus training distribution.}
Table~\ref{tab:ted_training} shows that OTSID's robustness mainly stems from observability-tempered inference, with degradation augmentation providing modest additional gains.
Without augmentation, OTSID achieves 71.2/57.7 under \emph{Extreme}, outperforming the strongest degradation-trained official baseline by 3.6/3.0 points; augmentation raises it to 72.9/58.8.
Across trackers, augmentation marginally improves ViPT but harms CADTrack at higher severities, whereas the modality-missing-oriented IPL benefits substantially.
Thus, augmentation is not universally beneficial; its gains depend on how the architecture handles unreliable or unavailable observations.

\subsection{Generalization to Hard Modality Missingness}

Table~\ref{tab:missing_results} shows that, without dedicated modality reconstruction, OTSID achieves the best performance on LasHeR245-Miss and trails the best RGBT234-Miss results by only 0.9/0.6 points.
These results demonstrate its effectiveness under hard modality missingness.
They support a unified observability view: absent streams provide no evidence, while $\rho_t$ weights correction by available evidence.

\begin{figure*}[t]
	\centering
	\includegraphics[width=0.80\linewidth]{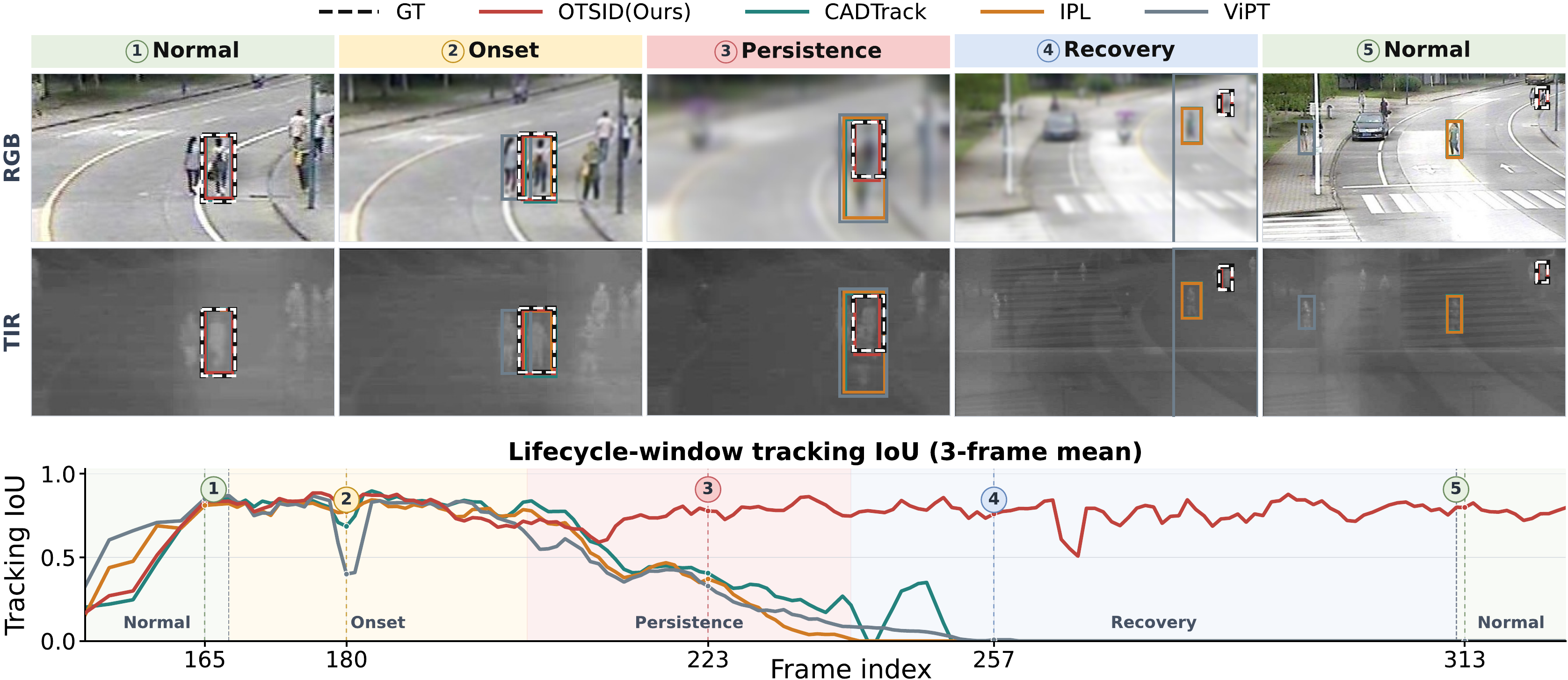}
	\caption{
		Qualitative comparison across the target-evidence degradation
		lifecycle.
	}
	\label{fig:qualitative_results}
\end{figure*}

\begin{figure}[t]
	\centering
	\includegraphics[width=0.85\linewidth]{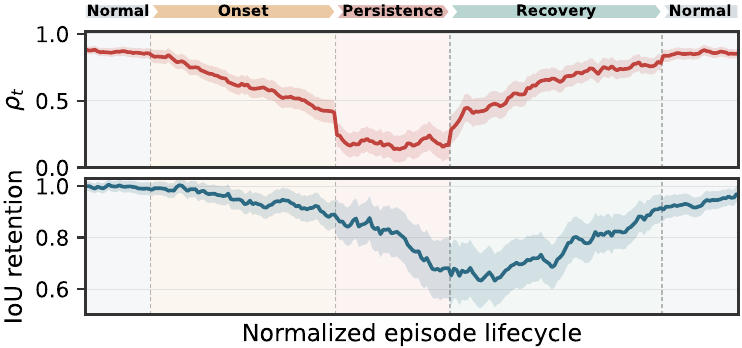}
	\caption{
		Lifecycle-aligned observation strength $\rho_t$ and IoU retention,
		averaged over 20 episodes; shading denotes 95\% confidence intervals.
	}
	\label{fig:observability_dynamics}
\end{figure}

\subsection{Ablation and Mechanism Analysis}

\noindent\textbf{Component ablation.}
Table~\ref{tab:ablation_main} shows that ablation gaps widen as degradation intensifies, indicating that the proposed components mainly improve robustness rather than Standard performance.
Among the observability factors, removing target relevance $R$ causes the largest \emph{Extreme} drop of 6.1/5.2, while removing relative reliability $Q$ and temporal validity $C$ causes drops of 2.3/2.7 and 1.8/1.6, respectively, showing that robust correction requires target-consistent, competitor-aware, and temporally non-redundant evidence.
For inference, replacing the learned temporal prior with the previous state causes the largest drop of 5.6/4.6, while setting $\rho_t=1$ incurs a 3.8/3.4 drop, highlighting the importance of short-horizon prediction and adaptive correction.
Absolute-state diffusion and direct innovation regression reduce \emph{Extreme} performance by 2.7/2.8 and 2.0/1.5, respectively, supporting both innovation parameterization and diffusion recovery.

\noindent\textbf{Observation-strength dynamics.}
Fig.~\ref{fig:observability_dynamics} shows that, without direct supervision, $\rho_t$ follows the target-evidence lifecycle, decreasing as evidence degrades and recovering as valid observations return.
Its changes precede the corresponding IoU decline and recovery, indicating that unreliable observation-induced corrections are suppressed before substantial drift.

\noindent\textbf{Qualitative and failure analysis.}
Fig.~\ref{fig:qualitative_results} shows that competing trackers often drift under degradation and fail to recover, whereas OTSID maintains more stable localization by combining temporal prediction with observability-tempered correction.
OTSID can still fail under prolonged frame freezing or when target evidence is simultaneously absent from both modalities, as the temporal prior may accumulate errors without valid observations.
Additional examples and failure analysis are provided in Supp.~C2.

\begin{table}[t]
	\centering
	\setlength{\tabcolsep}{1.4pt}
	
	\begin{tabular*}{0.98\columnwidth}{
			@{\extracolsep{\fill}}lcccc@{}
		}
		\toprule
		\multirow{2}{*}{\textbf{Method}}
		& \textbf{Params.}
		& \textbf{FLOPs}
		& \textbf{FPS}
		& \textbf{Ext.} \\
		& \textbf{(M, $\downarrow$)}
		& \textbf{(G, $\downarrow$)}
		& \textbf{($\uparrow$)}
		& \textbf{PR/SR ($\uparrow$)} \\
		\midrule
		
		ViPT
		& \textbf{93.4}
		& \textbf{45.8}
		& 40.2
		& 51.5/42.5 \\
		
		CADTrack
		& 130.5
		& 165.7
		& 34.1
		& 69.2/55.5 \\
		
		IPL
		& 184.1
		& 107.4
		& \textbf{48.2}
		& 59.4/48.2 \\
		
		\midrule
		
		\textbf{OTSID}
		& 208.3
		& 121.0
		& 44.6
		& \textbf{72.9/58.8} \\
		
		\bottomrule
	\end{tabular*}
	
	\caption{
		Efficiency--robustness on LasHeR-TED. 
		The efficiency is measured with batch size one on a single RTX4090.
	}
	\label{tab:efficiency}
\end{table}

\subsection{Efficiency Analysis}

Table~\ref{tab:efficiency} shows OTSID attaining the best \emph{Extreme} performance of 72.9/58.8 at 44.6 FPS, running faster than CADTrack with fewer FLOPs despite more parameters and improving over IPL by 13.5/10.6 points at moderate extra cost.
State-level diffusion therefore offers a favorable robustness--efficiency trade-off while remaining suitable for online tracking.
A detailed efficiency analysis is provided in Supp.~C3.

\section{Conclusion} 
We introduced dynamic target-evidence degradation, RGBT-TED, and OTSID, which estimates token-wise cross-modal observability to temper observation-induced correction in state innovation diffusion. 
Experiments under graded degradation and hard modality missingness show that robust RGB--T tracking depends not only on fusion, reconstruction, and degradation augmentation, but also on controlling how strongly current evidence revises the temporal prediction. 
Future work will explore longer-horizon modeling and explicit recovery for prolonged frame freezing and simultaneous target-evidence absence in both modalities.

\section*{Acknowledgments}

This work was supported by the National Natural Science Foundation of China (Grant No. 62672187) and the Guangdong Basic and Applied Basic Research Foundation (Grant No. 2025B1515120037).

\bibliography{aaai2027}

\clearpage
% Start the supplementary material with independent appendix numbering.
\setcounter{section}{0}
\setcounter{secnumdepth}{2}
\renewcommand{\thesection}{\Alph{section}}
\renewcommand{\thesubsection}{\thesection\arabic{subsection}}
\makeatletter
\renewcommand{\@seccntformat}[1]{%
  \csname the#1\endcsname
  \ifstrequal{#1}{section}{.}{}%
  \hspace{0.5em}}
\makeatother

% Preserve the original AAAI-style supplementary title block.
% The AAAI style disables \maketitle after its first use, so reproduce
% the same title-box layout here without invoking \maketitle a second time.
\title{Beyond Missing Modalities: A Dynamic Target-Evidence Degradation
Benchmark and Observability-Tempered State Innovation Diffusion for
RGB-T Tracking}
\author{Supplementary Material}
\affiliations{}
\setlength{\titlebox}{2.25in} % Restore the original standalone supplementary title-box height.
\makeatletter
\twocolumn[
  \vbox to \titlebox {%
    \hsize\textwidth%
    \linewidth\hsize%
    \vskip 0.625in minus 0.125in%
    \centering%
    {\LARGE\bf \@title \par}%
    \vskip 0.1in plus 0.5fil minus 0.05in%
    {\Large{\textbf{\@author\ifhmode\\\fi}}}%
    \vskip .2em plus 0.25fil%
    {\normalsize \aaai@affiliations\ifhmode\\\fi}%
    \vskip 1em plus 2fil%
  }%
]
\makeatother

\section*{Overview}

This supplementary material complements the main paper with benchmark specifications, implementation details, and additional experimental analysis.
Section~\ref{app:benchmark} details the RGBT-TED construction, including target-evidence conditions, degradation operators, episode templates, temporal lifecycles, severity configurations, dataset instantiation, metadata, benchmark statistics, and qualitative visualizations.
Section~\ref{sec:supp_implementation} provides the network, training, inference, and computational settings of OTSID.
Section~\ref{sec:supp_experiments} reports complete cross-dataset results, additional lifecycle and failure analyses, and detailed efficiency evaluations.

\section{Additional RGBT-TED Benchmark Details}
\label{app:benchmark}

\ted{} models target-evidence degradation along four controlled factors: affected modality, evidence condition, temporal lifecycle, and severity.
Episode templates define ordered non-normal evidence conditions, while the lifecycle controls their introduction, persistence, and recovery.
Evaluation covers \emph{Standard}, \emph{Mild}, \emph{Moderate}, \emph{Severe}, and \emph{Extreme}, with Standard denoting the unmodified observations.

Each source sequence receives one deterministic base episode generated with recipe seed 42.
The episode fixes the template, affected modalities, operators, temporal anchor, and random seed across degradation grades.
Mild, Moderate, and Severe share episode identity, anchors, and durations but vary operator parameters, whereas Extreme may also extend exposure.
Only observations are transformed; the original target trajectories, frame indices, and annotations remain unchanged.
Algorithm~\ref{alg:ted-generation} summarizes the generation procedure.

\begin{figure}[t]
\centering
\includegraphics[width=0.47\textwidth]{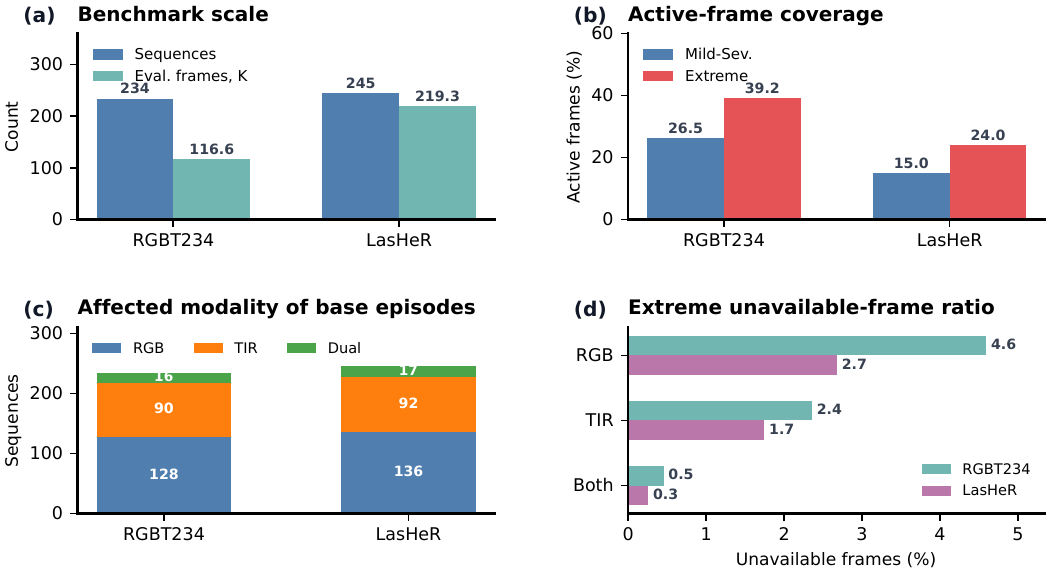}
\caption{Overview of \ted{} construction statistics. (a) Benchmark scale; (b) active-frame coverage under Mild--Severe and Extreme; (c) affected-modality distribution of base episodes; and (d) realized RGB, TIR, and simultaneous RGB--TIR unavailability under Extreme.}
\label{fig:appendix-a-overview}
\end{figure}

% \subsection{Target-Evidence Conditions and Degradation Operators}
\subsection{Target-Evidence Conditions and Operators}
\label{app:ted-operators}

The taxonomy is defined by evidence semantics rather than physical cause.
Besides the unmodified \emph{Normal} state, the schema defines four non-normal evidence conditions.
\emph{Degraded} evidence remains target-consistent but becomes weaker or less discriminative.
\emph{Misleading} evidence remains visually plausible but is stale or inconsistent with the current target state.
\emph{Missing} denotes the absence of usable current target evidence, while \emph{Recovering} denotes unstable evidence generated as observations return.
The \emph{Recovering} condition is distinct from the \emph{Recovery} lifecycle phase, because a Recovery interval may still contain non-normal evidence while an operator is gradually removed.
Complete modality absence is therefore one realization of Missing evidence rather than a separate benchmark task.

Table~\ref{tab:ted-operators} lists the 16 registered operators.
Modality availability indicates only whether a stream delivers an observation.
Frozen and black-screen observations remain delivered, while active frame drops are unavailable.
Thus, availability is distinct from evidence quality and temporal validity.

\begin{table}[t]
\centering
\small
\setlength{\tabcolsep}{2pt}
\begin{tabular}{@{}L{0.18\columnwidth}L{0.13\columnwidth}L{0.36\columnwidth}L{0.25\columnwidth}@{}}
\toprule
Condition & Modality & Operators & Controls \\
\midrule
\multirow{1}{*}{\emph{Degraded}}
& RGB & \emph{Motion blur}, \emph{defocus blur}, \emph{low light}, \emph{overexposure}, \emph{fog} & Blur, brightness, gamma, gain, fog strength \\
& TIR & \emph{Thermal noise}, \emph{thermal saturation}, \emph{fog attenuation} & Noise, gain, clipping, contrast, blur \\
\midrule
\multirow{1}{*}{\emph{Misleading}}
& RGB & \emph{Frame freeze} & Source-frame offset \\
& TIR & \emph{Frame freeze}, \emph{hot distractor} & Source offset, center, radius, strength \\
\midrule
\multirow{1}{*}{\emph{Missing}}
& RGB & \emph{Frame drop}, \emph{black screen} & Drop probability, opacity, residual noise \\
& TIR & \emph{Frame drop}, \emph{black screen} & Drop probability, opacity, residual noise \\
\midrule
\emph{Recovering} & RGB/TIR & \emph{Unstable recovery} & Jitter, noise, blur \\
\bottomrule
\end{tabular}
\caption{Registered \ted{} operators and controls grouped by evidence condition. Severity-specific settings are listed in Table~\ref{tab:ted-severity-settings}.}
\label{tab:ted-operators}
\end{table}

All transformations operate on source observations or recipe-specified distractors and do not use target annotations.
Ground-truth annotations are copied unchanged and retained only for standard initialization, evaluation, and optional diagnostic visualization.
No post-initialization annotation or degradation metadata, including condition, operator, phase, or severity, is exposed to trackers.

\begin{table}[t]
\centering
\small
\setlength{\tabcolsep}{2pt}
\begin{tabular}{@{}cL{0.7\columnwidth}c@{}}
\toprule
ID & Template description & States \\
\midrule
$T_1$ & RGB \emph{motion blur} & D \\
$T_2$ & RGB \emph{defocus blur} & D \\
$T_3$ & RGB \emph{low light} to \emph{black screen} with recovery & D $\rightarrow$ M $\rightarrow$ R \\
$T_4$ & RGB \emph{overexposure} & D \\
$T_5$ & RGB \emph{frame drop} burst & M \\
$T_6$ & RGB \emph{frame freeze} with recovery & L $\rightarrow$ R \\
$T_7$ & RGB \emph{black screen} with recovery & M $\rightarrow$ R \\
\midrule
$T_8$ & TIR \emph{thermal noise} & D \\
$T_9$ & TIR \emph{thermal saturation} & D \\
$T_{10}$ & TIR \emph{hot distractor} appearance and decay & L \\
$T_{11}$ & TIR \emph{frame drop} burst & M \\
$T_{12}$ & TIR \emph{frame freeze} with recovery & L $\rightarrow$ R \\
$T_{13}$ & TIR \emph{black screen} with recovery & M $\rightarrow$ R \\
\midrule
$T_{14}$ & RGB \emph{fog} and TIR \emph{fog attenuation} & D \\
$T_{15}$ & RGB \emph{low light} and \emph{motion blur} with recovery & D $\rightarrow$ R \\
$T_{16}$ & RGB \emph{overexposure} to \emph{frame freeze} with recovery & D $\rightarrow$ L $\rightarrow$ R \\
$T_{17}$ & TIR \emph{thermal noise} to \emph{hot distractor} & D $\rightarrow$ L \\
$T_{18}$ & Dual-modality \emph{frame drop} with recovery & M $\rightarrow$ R \\
$T_{19}$ & RGB \emph{blur} to \emph{black screen} with recovery & D $\rightarrow$ M $\rightarrow$ R \\
$T_{20}$ & Sensor recalibration with \emph{unstable recovery} & R \\
\bottomrule
\end{tabular}
\caption{Episode-template registry. D, L, M, and R denote Degraded, Misleading, Missing, and Recovering conditions, respectively; all templates follow the common Normal--Onset--Persistence--Recovery--Normal lifecycle.}
\label{tab:ted-templates}
\end{table}

\begin{figure}[t]
\centering
\includegraphics[width=0.95\columnwidth]{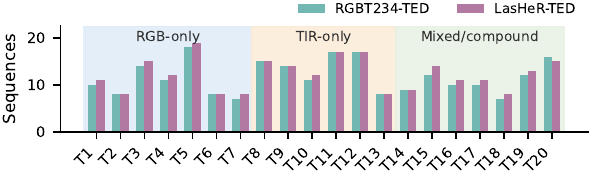}
\caption{Template assignment counts on \rgbtted{} and \lasherted{}, grouped into RGB-only, TIR-only, and mixed or compound templates.}
\label{fig:appendix-a-template-counts}
\end{figure}

\subsection{Episode Templates}

An episode template defines the ordered sequence of non-normal target-evidence conditions independently of the temporal lifecycle.
Each source sequence receives one deterministic base episode whose template, affected modalities, operators, temporal anchor, and random seed remain fixed across degradation grades.
The template specifies a single condition or an ordered transition, while the lifecycle assigns its Onset, Persistence, and Recovery intervals.
Grade-specific parameters and Extreme exposure extension vary without changing the underlying episode identity.
We write
\begin{equation}
\mathcal T_k=(c_1,c_2,\ldots,c_{N_k}), \qquad c_j\in\{\mathrm{D},\mathrm{L},\mathrm{M},\mathrm{R}\},
\label{eq:episode-template}
\end{equation}
where D, L, M, and R denote Degraded, Misleading, Missing, and Recovering conditions, respectively.
Table~\ref{tab:ted-templates} defines the 20 templates, and Fig.~\ref{fig:appendix-a-template-counts} shows their distributions on RGBT234 and LasHeR.
A base episode is represented as
\begin{equation}
\mathcal P=(S,k,\mathcal M,\mathcal D,t_{\mathrm{anc}},\boldsymbol\pi,\varsigma),
\label{eq:base-episode}
\end{equation}
where $S$ is the source sequence, $k$ the template identity, $\mathcal M\subseteq\{v,\tau\}$ the affected modalities, $\mathcal D$ the ordered operator list, $t_{\mathrm{anc}}$ the temporal anchor, $\boldsymbol\pi$ the canonical operator configuration, and $\varsigma$ the random seed.
Compound templates may contain consecutive or overlapping operators, resolved by the deterministic composition priority and event order stored in the recipe.
Each episode begins after initialization and is clipped at the sequence boundary when its planned lifecycle cannot be fully realized.

\begin{table*}[t]
\centering
\setlength{\tabcolsep}{6pt}
\begin{tabular}{@{}llcccc@{}}
\toprule
Operator & Parameter(s) & Mild & Moderate & Severe & Extreme \\
\midrule
RGB motion blur & Kernel & 7 & 15 & 25 & 51 \\
RGB defocus blur & $\sigma$ & 1.2 & 2.4 & 4.0 & 9.0 \\
RGB low light & Brightness/gamma & 0.72/1.25 & 0.52/1.55 & 0.32/1.90 & 0.02/3.00 \\
RGB overexposure & Gain/bias & 1.25/8 & 1.65/22 & 2.15/45 & 4.00/140 \\
RGB black screen & Opacity/noise & 0.55/6 & 0.75/4 & 0.92/2 & 1.00/0 \\
RGB fog & Strength & 0.18 & 0.32 & 0.52 & 0.90 \\
TIR thermal noise & Noise $\sigma$ & 6 & 13 & 25 & 70 \\
TIR saturation & Gain/clip percentile & 1.20/99.0 & 1.55/96.5 & 2.10/93.0 & 4.00/80.0 \\
TIR hot distractor & Radius/strength & 18/70 & 30/120 & 44/180 & 90/255 \\
TIR black screen & Opacity/noise & 0.55/5 & 0.75/3 & 0.92/1 & 1.00/0 \\
TIR fog attenuation & Four parameters & 0.85/4/0.5/1.5 & 0.68/8/1.0/3.0 & 0.48/12/1.8/5.0 & 0.15/24/4.0/12.0 \\
\midrule
RGB/TIR frame drop & Probability/mode & 0.15/prev. & 0.45/prev. & 0.85/black & 1.00/black \\
RGB/TIR frame freeze & Source offset (frames) & 0 & 3 & 10 & 30 \\
Unstable recovery & Jitter/noise/kernel & 0.10/5/5 & 0.22/12/11 & 0.36/22/19 & 0.65/50/35 \\
\bottomrule
\end{tabular}
\caption{Severity-specific operator settings. Fixed controls are omitted when unchanged across grades. TIR fog entries denote contrast/shift/blur-$\sigma$/noise-$\sigma$, and recovery entries denote brightness jitter/noise-$\sigma$/blur kernel. ``Prev.'' and ``black'' denote previous-frame and black-frame replacement, respectively.}
\label{tab:ted-severity-settings}
\end{table*}

\begin{figure}[t]
\centering
\includegraphics[width=0.95\columnwidth]{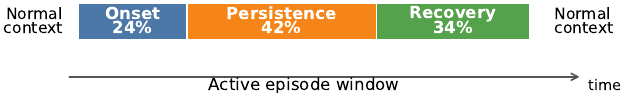}
\caption{Base-episode lifecycle. Percentages denote active-window shares; Normal context lies outside the window.}
\label{fig:appendix-a-lifecycle}
\end{figure}

\subsection{Temporal Lifecycle Construction}
\label{app:ted-lifecycle}

Every episode follows
\begin{equation}
\mathrm{Normal}\rightarrow\mathrm{Onset}\rightarrow\mathrm{Persistence}\rightarrow\mathrm{Recovery}\rightarrow\mathrm{Normal}.
\label{eq:lifecycle}
\end{equation}
Normal denotes source observations without benchmark-induced transformations, while their original illumination changes, occlusions, distractors, and sensor noise remain.
Onset introduces the degradation, Persistence sustains it or transitions between template conditions, and Recovery removes it through a decreasing or unstable envelope.
Let $t_0<t_1<t_2<t_3<t_4$ denote the contextual start and lifecycle boundaries.
The transformation is inactive in $[t_0,t_1)$, introduced in $[t_1,t_2)$, maintained or transitioned in $[t_2,t_3)$, and removed in $[t_3,t_4)$.

For a continuous operator, the grade-specific parameter trajectory is
\begin{align}
\boldsymbol\pi_t^{g}
&=\boldsymbol\pi_{0}+\alpha_t^g\left(\boldsymbol\pi_g-\boldsymbol\pi_{0}\right),
\label{eq:continuous-schedule}\\
\alpha_t^g
&=\begin{cases}
0, & t<t_1 \text{ or } t\geq t_4,\\
q_{\mathrm{on}}^g(t), & t_1\leq t<t_2,\\
1, & t_2\leq t<t_3,\\
q_{\mathrm{rec}}^g(t), & t_3\leq t<t_4.
\end{cases}
\label{eq:lifecycle-weight}
\end{align}
Here $\boldsymbol\pi_{0}$ is the no-effect configuration and $\boldsymbol\pi_g$ the grade-specific endpoint.
Unless operator-specific schedules are defined, $q_{\mathrm{on}}^g$ rises monotonically from zero to one and $q_{\mathrm{rec}}^g$ decreases toward zero.
Unstable recovery adds seeded brightness jitter, noise, and blur under a decreasing envelope.
Frame dropping uses a seeded activation mask with recipe-specified replacement, whereas frame freezing replays an earlier observation.
The Recovering evidence condition therefore remains distinct from the Recovery lifecycle phase.

Persistence may maintain one condition or partition $[t_2,t_3)$ into contiguous subintervals following $\mathcal T_k$.
The nominal active-window duration is derived from $0.38$ of the sequence length and clipped to 90--180 frames before sequence-boundary clipping.
Onset, Persistence, and Recovery occupy 24\%, 42\%, and 34\% of this window, respectively, as shown in Fig.~\ref{fig:appendix-a-lifecycle}.
Censored episodes may omit part of Recovery or the subsequent return to Normal, and all statistics use their realized frame-level labels.
RGB and TIR conditions are recorded separately to preserve concurrent cross-modal events.
The first-frame RGB--T observation remains unmodified in every evaluation setting.

\begin{algorithm}[t]
\caption{Generation of one \ted{} severity variant}
\label{alg:ted-generation}
\begin{algorithmic}[1]
\REQUIRE Source sequence $S$, base episode $\mathcal P$, and grade $g$
\ENSURE Transformed sequence $\widetilde S_g$ and metadata $\mathcal Z_g$
\STATE Instantiate grade-specific parameters and event intervals from $(\mathcal P,g)$
\STATE For Extreme, extend event ends according to the released coverage rule
\STATE Protect the initialization frame and clip all events to the sequence boundary
\FOR{each frame $t$ in $S$}
\STATE Evaluate active events and their continuous or discrete schedules
\STATE Apply active operators in recipe-defined order and preserve all annotations
\STATE Record realized evidence conditions and modality availability
\ENDFOR
\RETURN $\widetilde S_g$ and $\mathcal Z_g$
\end{algorithmic}
\end{algorithm}

\subsection{Severity Configurations}
\label{app:ted-severity}

The degradation grades are
\begin{equation}
\mathcal G_{\mathrm{deg}}=\{\mathrm{Mild},\mathrm{Moderate},\mathrm{Severe},\mathrm{Extreme}\},
\label{eq:severity-set}
\end{equation}
with Standard denoting the unmodified observations.
Each grade-specific episode $\mathcal P_g$ inherits the sequence, episode identity, affected modalities, template, operators, temporal anchor, and random seed from the same base episode.
Mild, Moderate, and Severe share event intervals and vary only operator parameters, whereas Extreme may also extend event ends, jointly increasing degradation strength and exposure.
This alignment supports direct comparison among the first three grades, with Extreme as the stress-test endpoint.

Within each operator, severity follows intended target-evidence degradation rather than raw parameter magnitude.
Nominal scaling factors of $0.35$, $0.65$, $1.0$, and $1.5$ are constrained by the operator-specific limits in Table~\ref{tab:ted-severity-settings}, with realized event parameters recorded in the released recipes.

Let $D_g$ denote the planned active-window duration under grade $g$.
\begin{equation}
D_{\mathrm{Mild}}
=
D_{\mathrm{Moderate}}
=
D_{\mathrm{Severe}}
\leq
D_{\mathrm{Extreme}}.
\label{eq:duration-schedule}
\end{equation}
Extreme requests a $2\times$ extension from the shared anchor.
For episodes initially below $50\%$ active-frame coverage, the extension is reduced as needed to satisfy this threshold.
Episodes already above the threshold are not shortened, and all events are clipped at the sequence boundary.
The extension may increase event overlap, so Extreme jointly varies parameters and exposure rather than isolating duration.

The normalized hot-distractor center is $(0.72,0.35)$ for Mild--Severe and $(0.60,0.45)$ for Extreme.
Parameter values are comparable only within the same operator.
Table~\ref{tab:ted-severity-settings} reports canonical settings, while the released sidecars provide exact realized event parameters.

\begin{figure}[t]
\centering
\includegraphics[width=0.9\columnwidth]{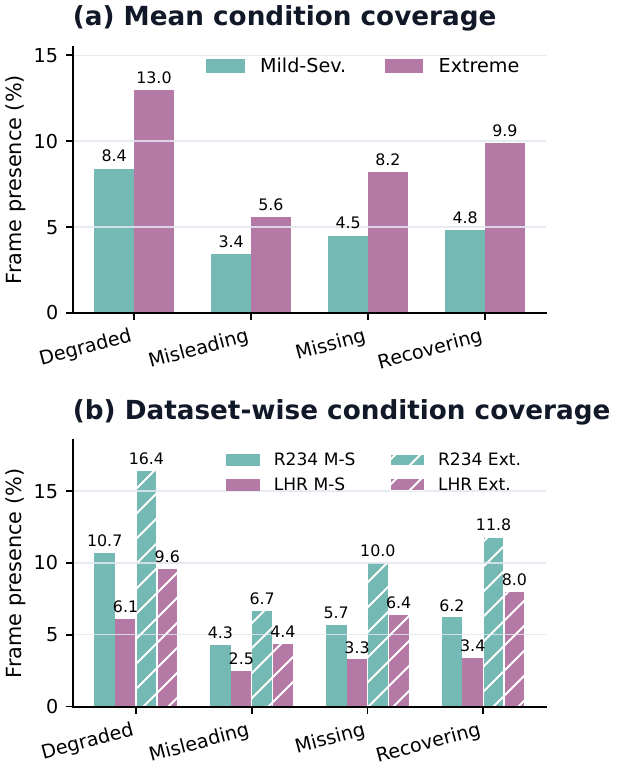}
\caption{Evidence-condition coverage. Top: unweighted mean across the two benchmarks; bottom: dataset-specific Degraded, Misleading, Missing, and Recovering coverage. Conditions are multi-label across modalities.}
\label{fig:appendix-a-statistics}
\end{figure}

\begin{figure}[t]
\centering
\includegraphics[width=0.9\columnwidth]{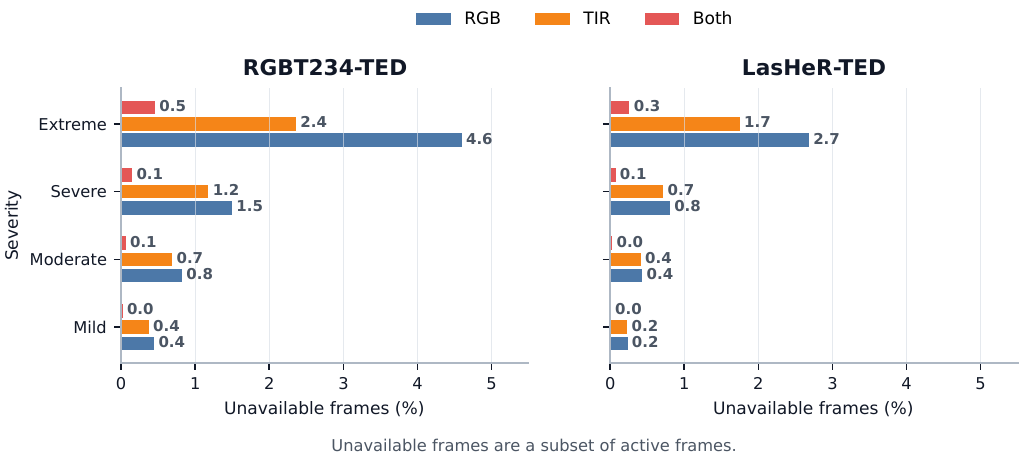}
\caption{Realized RGB, TIR, and joint RGB--TIR unavailability induced by active frame drops across severity grades.}
\label{fig:appendix-a-availability}
\end{figure}

\begin{figure}[t]
\centering
\includegraphics[width=0.9\columnwidth]{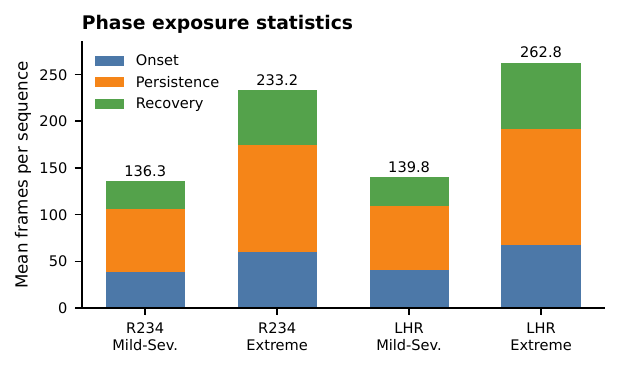}
\caption{Mean lifecycle-phase counts per sequence under Mild--Severe and Extreme. Totals may exceed active exposure because concurrent modality-specific phases are counted separately.}
\label{fig:appendix-a-phase-exposure}
\end{figure}

\begin{figure}[t]
\centering
\includegraphics[width=0.46\textwidth]{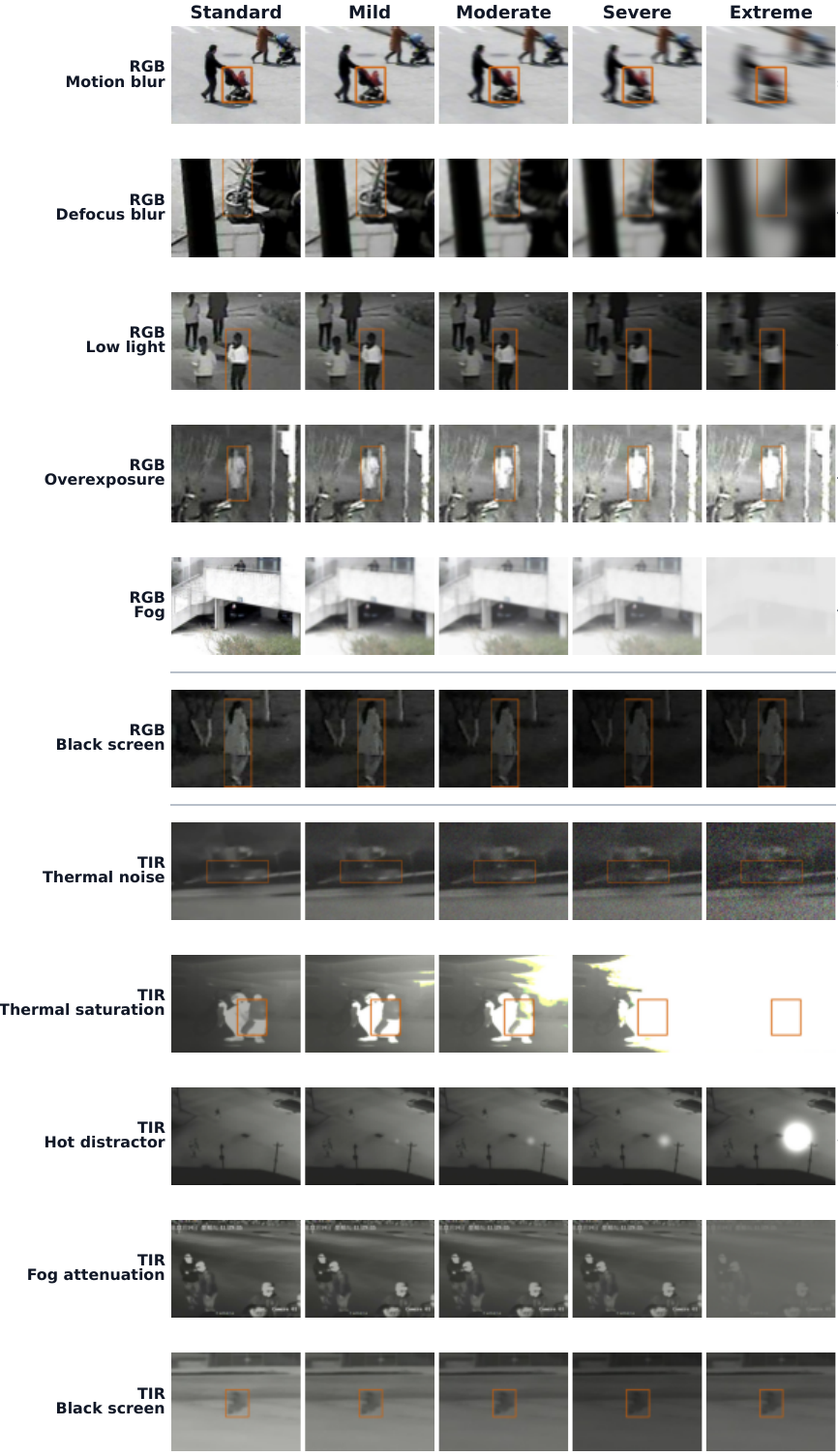}
\caption{Matched RGB and TIR operator examples across Standard--Extreme, showing progressively weakened, misleading, or missing target evidence.}
\label{fig:visual-atlas}
\end{figure}

\begin{figure}[t]
\centering
\includegraphics[width=0.9\columnwidth]{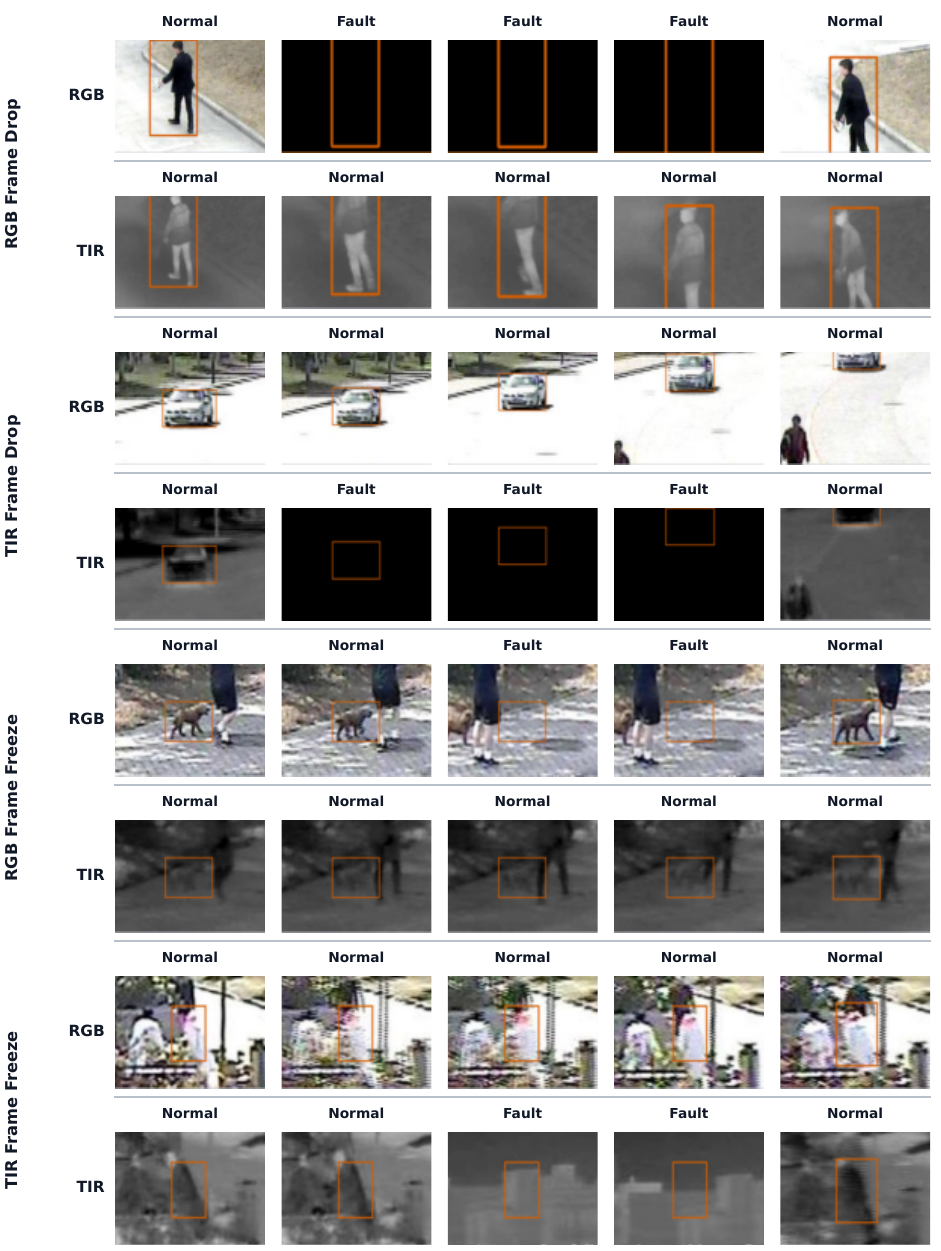}
\caption{Temporal examples of RGB and TIR frame dropping and freezing. Each block shows synchronized modality pairs before, during, and after the affected interval.}
\label{fig:temporal-atlas}
\end{figure}

\subsection{Dataset Instantiation and Metadata}
\label{app:ted-instantiation}

We instantiate the protocol on RGBT234 and LasHeR, yielding \rgbtted{} and \lasherted{}, respectively.
Only observations are transformed:
\begin{equation}
(I_t^v,I_t^\tau,B_t)
\longrightarrow
(\widetilde I_t^{v,g},\widetilde I_t^{\tau,g},B_t).
\label{eq:task-preserving-transform}
\end{equation}
Sequence length, frame rate, resolution, frame indices, target trajectories, and annotations are inherited from the source benchmark.
For an unaffected modality or inactive frame, $\widetilde I_t^{m,g}=I_t^m$.
Ground-truth boxes retain the original trajectory; under frame freezing, for example, a stale observation may show an earlier target position while $B_t$ denotes the current one, creating controlled misleading evidence.

\rgbtted{} retains all 234 sequences and 116,649 evaluated frame pairs from RGBT234.
\lasherted{} retains all 245 sequences and 220,703 source image pairs from LasHeR, with 219,307 valid paired frames used for formal evaluation because one sequence has a shorter annotation stream.
All \lasherted{} evaluation statistics use this valid intersection.
At the sequence level, \rgbtted{} contains 128 RGB-only, 90 TIR-only, and 16 dual-modality episodes, while \lasherted{} contains 136, 92, and 17, respectively.
Sequence-boundary clipping yields 11 censored episodes on \rgbtted{} and 14 on \lasherted{}.

The release provides one base-episode recipe per source sequence and one realized sidecar per severity variant.
Base records store the sequence, template, affected modalities, temporal anchor, operators, and seed.
Event records store intervals, modalities, conditions, phases, operators, grades, and realized parameters, while frame records store active events, per-modality conditions, and availability.
Separate sidecars capture grade-specific states and activation masks, as well as the duration and overlap changes introduced by Extreme.
These records support deterministic regeneration and stratified analysis, while degradation metadata remains hidden from trackers.

Evaluation uses fixed base recipes independently of training-time augmentation.
The LasHeR training split is used only for online degradation augmentation, as described in Section~\ref{sec:supp_training}, and not for evaluation.
Trackers receive the transformed RGB--T observations, stream-presence indicators, and standard first-frame initialization; no subsequent annotation or degradation metadata is exposed.

\subsection{Benchmark Statistics and Visualization}
\label{app:ted-statistics}

\paragraph{Coverage and composition.}
Coverage is computed from frozen recipes and realized frame-level metadata, independently of tracker output.
Let $\mathcal F$ be the evaluated paired-frame set and $\mathcal S_{t,g}^m\subseteq\{\mathrm{D},\mathrm{L},\mathrm{M},\mathrm{R}\}$ the non-normal condition set of modality $m$ at frame $t$ under grade $g$.
For condition $s\in\{\mathrm{D},\mathrm{L},\mathrm{M},\mathrm{R}\}$, we define
\begin{equation}
\begin{aligned}
r_{\mathrm{aff}}^g
&=\frac{|\{t\in\mathcal F:\mathcal S_{t,g}^v\cup\mathcal S_{t,g}^\tau\neq\varnothing\}|}{|\mathcal F|},\\
r_s^g
&=\frac{|\{t\in\mathcal F:s\in\mathcal S_{t,g}^v\cup\mathcal S_{t,g}^\tau\}|}{|\mathcal F|}.
\end{aligned}
\label{eq:coverage-ratios}
\end{equation}
The denominator counts paired frames rather than modality--frame pairs.
Because RGB and TIR conditions may differ at the same timestamp, condition ratios are multi-label and need not sum to active-frame coverage.
Unavailability is reported separately because only active frame drops remove a modality; degraded, frozen, and black-screen observations remain delivered.
Figure~\ref{fig:appendix-a-overview} summarizes the overall construction, while Figs.~\ref{fig:appendix-a-statistics} and~\ref{fig:appendix-a-availability} detail condition coverage and severity-wise unavailability.

Mild--Severe active-frame coverage is 26.46\% on \rgbtted{} and 15.04\% on \lasherted{}, increasing under Extreme to 39.24\% and 23.96\%, respectively.
For Mild--Severe, Degraded/Misleading/Missing/Recovering coverage is 10.71/4.34/5.66/6.15\% on \rgbtted{} and 6.13/2.49/3.31/3.44\% on \lasherted{}.
Under Extreme, the corresponding values rise to 16.37/6.72/9.97/11.84\% and 9.56/4.42/6.40/7.95\%.
The shared Mild--Severe coverage follows from aligned event intervals, whereas Extreme additionally extends exposure.

\paragraph{Lifecycle exposure.}
Mean active-frame exposure increases from 131.9 to 195.6 frames per sequence on \rgbtted{} and from 135.5 to 215.8 on \lasherted{} from Mild--Severe to Extreme.
Mean Onset/Persistence/Recovery counts increase from 39.0/66.6/30.7 to 59.7/114.5/59.0 on \rgbtted{} and from 40.9/68.1/30.8 to 67.1/124.5/71.2 on \lasherted{}.
These counts may overlap across concurrent modality-specific events and need not sum to active-frame exposure.
Figure~\ref{fig:appendix-a-phase-exposure} summarizes the realized phase exposure.

\paragraph{Qualitative visualization.}
Figures~\ref{fig:visual-atlas} and~\ref{fig:temporal-atlas} show representative observations generated from frozen recipes.
The visual atlas isolates severity-dependent appearance changes using matched source observations, while the temporal atlas shows synchronized RGB--T frame dropping and freezing.
Examples are selected to cover operator and modality types rather than maximize tracker failure.

\clearpage
\section{Implementation Details}
\label{sec:supp_implementation}

This section summarizes the architecture, training, and inference settings used across all benchmarks.

\subsection{Network Configuration}

\paragraph{Input, state, and modality encoders.}
We use the first-frame target as a fixed template and crop the template and search regions with area factors of $2.0$ and $4.0$, respectively.
The crops are resized to $128\times128$ and $256\times256$ using bilinear interpolation, while out-of-image regions are padded with the per-image channel mean.
For backbone input, thermal images are replicated to three channels, and both modalities are normalized using ImageNet statistics.
The target state is represented in normalized image coordinates:
\begin{equation}
 s_t=\left(\frac{c_{x,t}}{W},\frac{c_{y,t}}{H},\log\frac{w_t}{W},\log\frac{h_t}{H}\right).
 \label{eq:supp_state_normalization}
\end{equation}
The same parameterization is used for temporal prediction, supervision, and innovation diffusion and is mapped back to image coordinates for output.
The RGB and thermal branches use independently parameterized ViT-B/16 encoders initialized from OSTrack.
Although initialized from OSTrack weights, template and search crops are encoded in separate forward passes rather than through joint template--search attention.
Final-layer template tokens are therefore extracted once and cached throughout each sequence, with no online template update.

\paragraph{Temporal prediction.}
The latest $L=8$ estimated states are embedded by a two-layer MLP and processed by a two-layer transformer encoder with learned temporal positional embeddings.
A two-layer MLP predicts a displacement relative to the latest state:
\begin{equation}
 \bar{s}_t=\widehat{s}_{t-1}+\Delta s_t.
\end{equation}
The history buffer is initialized with repeated first-frame states and then updated with detached state estimates.

\paragraph{Observability estimation.}
For temporal validity, we use a separate pre-backbone single-channel path.
RGB observations are converted to luminance, while thermal observations retain their single-channel intensity after scaling to $[0,1]$; both are then resized to $32\times32$.
For the first delivered observation of each modality, temporal validity is initialized to one.
Thereafter, the mean $\ell_1$ distance to the latest delivered observation of the same modality is computed with $D_m=1024$.
The modality-specific bias $b_C^m$ and effective temperature $\tau_C^m$ are learnable scalars initialized to $0.03$ and $0.01$, respectively.
All learnable temperatures are parameterized by softplus, and the reported values refer to their effective initial values; the corresponding unconstrained parameters are initialized using the inverse softplus transformation.
For target relevance, $W_q^m$ and $W_k^m$ project the 768-dimensional backbone features to 256 dimensions before $\ell_2$ normalization and cosine similarity.
We use $\tau_a=0.07$, while $b_R^m$ and the effective temperature $\tau_R^m$ are initialized to $0.20$ and $0.10$, respectively.
A search token is labeled positive when the center of its image patch lies inside the ground-truth box.
For relative response reliability, the competitor set excludes a Chebyshev neighborhood of radius two:
\begin{equation}
 \mathcal C(i)=\left\{k:\max\left(|u_k-u_i|,|v_k-v_i|\right)>2\right\}.
 \label{eq:supp_competitor_set}
\end{equation}
We set $\tau_c=0.10$ and initialize the effective learnable modality-specific temperature $\tau_Q^m$ to $0.10$.

\paragraph{Evidence construction.}
Each search token is concatenated with a 64-dimensional sine--cosine spatial encoding and projected to 256 dimensions by a modality-specific MLP.
All available tokens are ranked jointly by observability, and the global top $K=32$ tokens are retained without modality-specific quotas.
We use $\varepsilon=10^{-6}$ in evidence aggregation and apply the resulting $\rho_t\in[0,1]$ without additional normalization or clipping.
When no observation token is available, we set $(e_t,\rho_t)=(\mathbf 0,0)$ and use the prior denoising branch only.

\paragraph{Innovation denoiser.}
The forward process uses $N=1000$ theoretical diffusion steps indexed by $t\in\{1,\ldots,N\}$, with a linear noise schedule from $\beta_1=10^{-4}$ to $\beta_N=2\times10^{-2}$.
The implementation stores these steps with zero-based indices $\{0,\ldots,999\}$.
The noisy innovation, sinusoidal timestep embedding, and temporal context are projected to 256 dimensions and added before entering three residual MLP blocks.
The prior head maps the shared feature to a four-dimensional noise estimate, while the observation head conditions the shared feature on the projected evidence and predicts the observation-dependent correction.

\begin{table}[t]
 \centering
 \setlength{\tabcolsep}{2mm}
 \renewcommand{\arraystretch}{1.03}
 \begin{tabular}{@{}p{0.43\columnwidth}p{0.49\columnwidth}@{}}
  \toprule
  \textbf{Item} & \textbf{Setting} \\
  \midrule
  Backbones & Two independent ViT-B/16 \\
  Backbone configuration & 12 blocks, 768 dim, 12 heads \\
  Template/search size & $128^2/256^2$ \\
  Template/search tokens & $64/256$ \\
  Temporal encoder & 2 layers, 256 dim, 4 heads \\
  History length $L$ & 8 \\
  Query/key dimension & 256 \\
  Evidence dimension & 256 \\
  Evidence projection & $832\!\rightarrow\!512\!\rightarrow\!256$ \\
  Selected tokens $K$ & 32 \\
  Initial $b_C^m/\tau_C^m$ & $0.03/0.01$ \\
  Fixed $\tau_a$ & 0.07 \\
  Initial $b_R^m/\tau_R^m$ & $0.20/0.10$ \\
  Fixed $\tau_c$/initial $\tau_Q^m$ & $0.10/0.10$ \\
  Competitor radius & 2 \\
  Stabilizer $\varepsilon$ & $10^{-6}$ \\
  Diffusion schedule & 1000-step linear \\
  $\beta_1/\beta_N$ & $10^{-4}/2\times10^{-2}$ \\
  Denoising backbone & 3 residual MLP blocks \\
  DDIM steps/indices & $4/\{999,666,333,0\}$ \\
  DDIM $\eta$ & 0 \\
  Epochs/batch size & $60/32$ \\
  Encoder/other LR & $10^{-5}/10^{-4}$ \\
  Weight decay & $10^{-4}$ \\
  Gradient clipping & 0.1 \\
  $\lambda_{\mathrm{state}}/\lambda_R$ & $1.0/1.0$ \\
  $p_{\mathrm{deg}}/p_{\mathrm{miss}}$ & $0.5/0.2$ \\
  $p_{\mathrm{cond}}$ & 0.1 \\
  Training/noise seed & $42/0$ \\
  Training AMP & Enabled \\
  \bottomrule
 \end{tabular}
 \caption{Implementation configuration of OTSID.}
 \label{tab:supp_implementation}
\end{table}

\subsection{Training Configuration}
\label{sec:supp_training}

\paragraph{Training data and sampling.}
OTSID is trained on the LasHeR training split for 60 epochs.
Each instance contains fixed first-frame templates, a current search frame, and up to eight preceding frames processed sequentially to construct the estimated-state history.
Previous state estimates are detached, and only current-frame losses contribute gradients.

\paragraph{Data perturbations.}
Standard augmentation includes horizontal flipping with probability $0.5$, center and scale jittering, and RGB color jittering with probability $0.2$.
Thermal inputs use only geometric perturbations.
Target-evidence degradation is applied with probability $p_{\mathrm{deg}}=0.5$, with RGB-only, thermal-only, and dual-modality patterns sampled with probabilities $0.4$, $0.4$, and $0.2$.
The evidence condition and applicable operator are sampled uniformly, as is the severity grade from Mild to Extreme.
Modality dropping is applied with probability $p_{\mathrm{miss}}=0.2$; when applied, exactly one modality is dropped, with RGB and thermal selected equally.
Observation-conditioning dropout sets $(e_t,\rho_t)=(\mathbf 0,0)$ with probability $p_{\mathrm{cond}}=0.1$.
The three perturbation mechanisms are sampled independently.

\paragraph{Relevance supervision and losses.}
The training validity mask sets $V_t^m=0$ for stale, replayed, or evidence-free observations and retains $V_t^m=1$ when current target support remains available.
The mask affects only the target-relevance loss and is not used during inference.
The focal relevance loss uses $\alpha=0.25$ and $\gamma=2$ and is averaged over valid labeled tokens.
The state loss is
\begin{equation}
 \mathcal L_{\mathrm{state}}=5\mathcal L_1+2\mathcal L_{\mathrm{GIoU}}.
\end{equation}
We set $\lambda_{\mathrm{state}}=\lambda_R=1.0$ and sample theoretical diffusion steps uniformly from $\{1,\ldots,1000\}$, corresponding to zero-based implementation indices $\{0,\ldots,999\}$.

\paragraph{Optimization.}
We use AdamW with $\beta_1=0.9$, $\beta_2=0.999$, $\epsilon=10^{-8}$, and weight decay $10^{-4}$.
The encoder learning rate is $10^{-5}$, while all newly introduced modules use $10^{-4}$.
Both parameter groups are warmed up linearly for five epochs and then follow the same multiplicative cosine-decay schedule, preserving their $1{:}10$ learning-rate ratio.
The final learning rates are $10^{-7}$ for the encoders and $10^{-6}$ for the newly introduced modules.
Gradients are clipped to an $\ell_2$ norm of $0.1$, and training uses automatic mixed precision.
The reported model is the final-epoch checkpoint trained once with seed 42.

\subsection{Inference Configuration}

\paragraph{Initialization and DDIM sampling.}
The first-frame annotation initializes the target state, fixed templates, and eight-entry history buffer.
At each subsequent frame, search regions are centered at the temporal prediction $\bar{s}_t$.
$A_t^m=1$ if modality $m$ is delivered by the input interface; otherwise, its branch is bypassed and contributes no tokens.
A delivered black-screen observation therefore has $A_t^m=1$ despite containing no usable target evidence.
Inference uses four deterministic DDIM steps with $\eta=0$ at zero-based implementation indices $\{999,666,333,0\}$, corresponding to theoretical steps $\{1000,667,334,1\}$.
A four-dimensional Gaussian vector generated once with seed 0 is reused as the initial innovation noise for every frame and sequence.
The recovered log-scale state components are exponentiated when converting the prediction back to a bounding box, ensuring positive width and height.

\paragraph{Per-frame inference.}
\begin{algorithm}[t]
\caption{Per-frame inference of OTSID}
\label{alg:inference}
\begin{algorithmic}[1]
\REQUIRE History $\mathcal H_{t-1}$, fixed templates, delivered RGB--T observations, and presence indicators $A_t^m$
\ENSURE Estimated state $\widehat{s}_t$
\STATE Predict the prior state $\bar{s}_t$ from the latest $L=8$ estimated states
\STATE Crop modality-specific search regions centered at $\bar{s}_t$
\STATE For each modality with $A_t^m=1$, extract search tokens and estimate their observability $O_{t,i}^m$
\STATE Select the joint top-$K$ tokens and construct the evidence $e_t$ and observation strength $\rho_t$
\STATE If no observation token is available, set $(e_t,\rho_t)=(\mathbf{0},0)$
\STATE Recover the state innovation $\widehat r_t^0$ using four deterministic DDIM steps conditioned on $(\bar{s}_t,e_t,\rho_t)$
\STATE Reconstruct $\widehat{s}_t=\bar{s}_t+\widehat r_t^0$ and update $\mathcal H_t$
\RETURN $\widehat{s}_t$
\end{algorithmic}
\end{algorithm}

At each frame, OTSID predicts a temporal prior from recent state history and centers modality-specific search regions on it.
RGB and TIR tokens are scored by target observability, jointly selected, and aggregated into evidence $e_t$ and observation strength $\rho_t$.
If no observation token is available, $(e_t,\rho_t)=(\mathbf{0},0)$ yields a prior-dominated update.
Four deterministic DDIM steps recover the state innovation, which updates the temporal prior.
Inference uses only delivered observations, stream-presence indicators, fixed templates, and estimated-state history, without degradation metadata or post-initialization annotations.

\subsection{Computational Environment}

The model is implemented in Python 3.10 and PyTorch 2.2.2 with CUDA 12.1 and cuDNN 8.9 on Ubuntu 22.04.
Training uses four NVIDIA RTX 4090 GPUs with a total batch size of 32, while evaluation uses one RTX 4090 with 24 GB memory.
Runtime is measured with batch size one after 200 warm-up frames over 2,000 timed frames using \texttt{torch.cuda.synchronize()}.
The reported FPS excludes disk I/O and the one-time first-frame template encoding, but includes preprocessing, search-region modality encoding, observability estimation, four-step DDIM sampling, state reconstruction, and history update.
Parameter counts include both modality encoders and all newly introduced modules.
FLOPs are computed using \texttt{fvcore} with one template and one search input per modality; because template features are cached during tracking, this is a conservative one-frame accounting rather than the steady-state per-frame cost.

\begingroup

\newcommand{\mixbestres}[4]{%
	\ensuremath{%
		\mathbf{#1}_{\scriptscriptstyle\downarrow #3}
		\,/\,
		\mathbf{#2}_{\scriptscriptstyle\uparrow #4}
	}%
}

\newcommand{\stdprbestres}[2]{%
	\ensuremath{\mathbf{#1}\,/\,#2}%
}

\newcommand{\stdsrbestres}[2]{%
	\ensuremath{#1\,/\,\mathbf{#2}}%
}

\newcommand{\stdprsecondres}[2]{%
	\ensuremath{\underline{#1}\,/\,#2}%
}

\newcommand{\stdsrsecondres}[2]{%
	\ensuremath{#1\,/\,\underline{#2}}%
}

\newcommand{\degprsecondres}[4]{%
	\ensuremath{%
		\underline{#1}_{\scriptscriptstyle\downarrow #3}
		\,/\,
		#2_{\scriptscriptstyle\downarrow #4}
	}%
}

\newcommand{\degsrsecondres}[4]{%
	\ensuremath{%
		#1_{\scriptscriptstyle\downarrow #3}
		\,/\,
		\underline{#2}_{\scriptscriptstyle\downarrow #4}
	}%
}

\begin{table*}[t]
	\centering
	\setlength{\tabcolsep}{1mm}
	\renewcommand{\arraystretch}{1.03}
	\begin{tabular*}{0.99\textwidth}{
			@{\extracolsep{\fill}}lllllll@{}
		}
		\toprule
		
		\multirow{2}{*}{\textbf{Method}}
		& \multirow{2}{*}{\textbf{Pub.}}
		& \multicolumn{1}{c}{\textbf{RGBT234}}
		& \multicolumn{4}{c}{\textbf{RGBT234-TED}} \\
		\cmidrule(r){3-3}
		\cmidrule(l){4-7}
		&
		& \multicolumn{1}{c}{\textbf{Std.}}
		& \multicolumn{1}{c}{\textbf{Mild}}
		& \multicolumn{1}{c}{\textbf{Mod.}}
		& \multicolumn{1}{c}{\textbf{Sev.}}
		& \multicolumn{1}{c}{\textbf{Ext.}} \\
		\midrule
		
		ViPT
		& CVPR'23
		& \stdres{83.5}{61.7}
		& \degresult{78.8}{57.4}{4.7}{4.3}
		& \degresult{77.2}{56.1}{6.3}{5.6}
		& \degresult{73.7}{53.7}{9.8}{8.0}
		& \degresult{69.9}{51.2}{13.6}{10.5} \\
		
		TBSI
		& CVPR'23
		& \stdres{85.8}{62.5}
		& \degresult{83.2}{60.3}{2.6}{2.2}
		& \degresult{81.9}{59.3}{3.9}{3.2}
		& \degresult{80.9}{58.5}{4.9}{4.0}
		& \degresult{77.5}{56.0}{8.3}{6.5} \\
		
		UnTrack
		& CVPR'24
		& \stdres{84.2}{62.5}
		& \degresult{78.3}{56.9}{5.9}{5.6}
		& \degresult{75.7}{55.1}{8.5}{7.4}
		& \degresult{73.7}{53.6}{10.5}{8.9}
		& \degresult{68.6}{50.1}{15.6}{12.4} \\
		
		CKD
		& MM'24
		& \stdsrbestres{90.0}{67.4}
		& \degsrsecondres{87.2}{64.1}{2.8}{3.3}
		& \degresult{86.6}{63.3}{3.4}{4.1}
		& \degresult{85.3}{62.3}{4.7}{5.1}
		& \degsrsecondres{83.1}{60.6}{6.9}{6.8} \\
		
		SDSTrack
		& CVPR'24
		& \stdres{84.8}{63.5}
		& \degresult{81.0}{58.5}{3.8}{5.0}
		& \degresult{80.7}{58.2}{4.1}{5.3}
		& \degresult{78.5}{56.8}{6.3}{6.7}
		& \degresult{74.4}{53.9}{10.4}{9.6} \\
		
		AINet
		& AAAI'25
		& \stdsrsecondres{89.2}{67.3}
		& \degresult{87.0}{64.0}{2.2}{3.3}
		& \degresult{86.2}{63.1}{3.0}{4.2}
		& \degresult{85.4}{62.5}{3.8}{4.8}
		& \degresult{82.9}{60.5}{6.3}{6.8} \\
		
		STTrack
		& AAAI'25
		& \stdres{89.8}{66.7}
		& \degresult{87.5}{63.7}{2.3}{3.0}
		& \degresult{86.5}{62.8}{3.3}{3.9}
		& \degresult{84.6}{61.4}{5.2}{5.3}
		& \degresult{82.1}{59.5}{7.7}{7.2} \\
		
		CADTrack
		& AAAI'26
		& \stdprbestres{90.9}{65.6}
		& \degsecondres{89.1}{64.1}{1.8}{1.5}
		& \degsecondres{88.9}{64.0}{2.0}{1.6}
		& \degsecondres{87.9}{63.1}{3.0}{2.5}
		& \degsecondres{84.5}{60.6}{6.4}{5.0} \\
		
		\midrule
		
		IPL
		& IJCV'25
		& \stdres{88.3}{65.7}
		& \degresult{85.2}{62.2}{3.1}{3.5}
		& \degresult{83.8}{61.3}{4.5}{4.4}
		& \degresult{82.2}{60.1}{6.1}{5.6}
		& \degresult{78.2}{57.1}{10.1}{8.6} \\
		
		SCDT$^{\dagger}$
		& CVPR'26
		& \stdres{91.1}{67.0}
		& \degresult{88.3}{63.6}{2.8}{3.4}
		& \degresult{84.5}{60.6}{6.6}{6.4}
		& \degresult{83.2}{60.0}{7.9}{7.0}
		& \degresult{77.3}{56.9}{13.8}{10.1} \\
		
		\midrule
		
		\textbf{OTSID}
		& Ours
		& \stdprsecondres{90.5}{66.8}
		& \mixbestres{90.1}{67.2}{0.4}{0.4}
		& \degbestres{89.7}{66.2}{0.8}{0.6}
		& \degbestres{88.2}{65.6}{2.3}{1.2}
		& \degbestres{87.4}{63.6}{3.1}{3.2} \\
		
		\midrule
		
		\multirow{2}{*}{\textbf{Method}}
		& \multirow{2}{*}{\textbf{Pub.}}
		& \multicolumn{1}{c}{\textbf{LasHeR}}
		& \multicolumn{4}{c}{\textbf{LasHeR-TED}} \\
		\cmidrule(r){3-3}
		\cmidrule(l){4-7}
		&
		& \multicolumn{1}{c}{\textbf{Std.}}
		& \multicolumn{1}{c}{\textbf{Mild}}
		& \multicolumn{1}{c}{\textbf{Mod.}}
		& \multicolumn{1}{c}{\textbf{Sev.}}
		& \multicolumn{1}{c}{\textbf{Ext.}} \\
		\midrule
		
		ViPT
		& CVPR'23
		& \stdres{65.1}{52.5}
		& \degresult{59.7}{48.7}{5.4}{3.8}
		& \degresult{58.1}{47.3}{7.0}{5.2}
		& \degresult{56.4}{46.1}{8.7}{6.4}
		& \degresult{51.5}{42.5}{13.6}{10.0} \\
		
		TBSI
		& CVPR'23
		& \stdres{69.2}{55.6}
		& \degresult{66.1}{53.5}{3.1}{2.1}
		& \degresult{64.8}{52.3}{4.4}{3.3}
		& \degresult{64.0}{51.8}{5.2}{3.8}
		& \degresult{61.6}{50.1}{7.6}{5.5} \\
		
		UnTrack
		& CVPR'24
		& \stdres{64.6}{51.3}
		& \degresult{57.2}{46.8}{7.4}{4.5}
		& \degresult{56.1}{45.9}{8.5}{5.4}
		& \degresult{53.9}{44.4}{10.7}{6.9}
		& \degresult{50.3}{41.8}{14.3}{9.5} \\
		
		CKD
		& MM'24
		& \stdres{73.2}{58.1}
		& \degresult{69.4}{56.0}{3.8}{2.1}
		& \degresult{68.7}{55.2}{4.5}{2.9}
		& \degresult{67.6}{54.5}{5.6}{3.6}
		& \degresult{66.5}{53.8}{6.7}{4.3} \\
		
		SDSTrack
		& CVPR'24
		& \stdres{66.5}{53.1}
		& \degresult{63.4}{51.2}{3.1}{1.9}
		& \degresult{63.1}{50.8}{3.4}{2.3}
		& \degresult{61.4}{49.7}{5.1}{3.4}
		& \degresult{58.3}{47.4}{8.2}{5.7} \\
		
		AINet
		& AAAI'25
		& \stdres{74.2}{59.1}
		& \degresult{69.1}{55.8}{5.1}{3.3}
		& \degresult{68.3}{55.2}{5.9}{3.9}
		& \degresult{67.5}{54.5}{6.7}{4.6}
		& \degresult{64.2}{52.0}{10.0}{7.1} \\
		
		STTrack
		& AAAI'25
		& \stdsecondres{76.0}{60.3}
		& \degresult{71.0}{56.9}{5.0}{3.4}
		& \degresult{71.0}{56.8}{5.0}{3.5}
		& \degresult{68.3}{54.8}{7.7}{5.5}
		& \degresult{66.0}{53.2}{10.0}{7.1} \\
		
		CADTrack
		& AAAI'26
		& \stdres{75.8}{60.2}
		& \degsecondres{73.4}{58.7}{2.4}{1.5}
		& \degsecondres{72.2}{57.8}{3.6}{2.4}
		& \degsecondres{70.9}{56.7}{4.9}{3.5}
		& \degsecondres{69.2}{55.5}{6.6}{4.7} \\
		
		\midrule
		
		IPL
		& IJCV'25
		& \stdres{69.4}{55.3}
		& \degresult{65.1}{52.6}{4.3}{2.7}
		& \degresult{63.5}{51.4}{5.9}{3.9}
		& \degresult{62.3}{50.4}{7.1}{4.9}
		& \degresult{59.4}{48.2}{10.0}{7.1} \\
		
		SCDT$^{\dagger}$
		& CVPR'26
		& \stdres{75.4}{59.0}
		& \degresult{66.3}{53.8}{9.1}{5.2}
		& \degresult{61.4}{50.8}{14.0}{8.2}
		& \degresult{60.6}{49.9}{14.8}{9.1}
		& \degresult{57.4}{47.9}{18.0}{11.1} \\
		
		\midrule
		
		\textbf{OTSID}
		& Ours
		& \stdbestres{76.2}{61.1}
		& \gainbestres{77.3}{62.1}{1.1}{1.0}
		& \gainbestres{76.6}{61.5}{0.4}{0.4}
		& \degbestres{75.9}{60.9}{0.3}{0.2}
		& \degbestres{72.9}{58.8}{3.3}{2.3} \\
		
		\bottomrule
	\end{tabular*}
    \caption{Complete comparison on RGBT234, LasHeR, and their RGBT-TED variants. Results are PR/SR (\%, $\uparrow$), with subscripts denoting changes from Standard. Best and second-best official results are bold and underlined, respectively, with all ties underlined. $^{\dagger}$ SCDT is re-implemented without official code or checkpoints, excluded from ranking, and included only for reference.}
	\label{tab:full_ted_results}
\end{table*}

\endgroup

\section{Additional Experimental Results and Analysis}
\label{sec:supp_experiments}

This section reports complete cross-dataset results, lifecycle-aligned qualitative analysis, and detailed efficiency evaluation.

\subsection{Complete Results on RGBT234-TED and LasHeR-TED}
\label{sec:supp_complete_ted_results}

Table~\ref{tab:full_ted_results} reports complete results on RGBT234-TED and consolidates the LasHeR-TED results from the main paper for direct comparison.
Because all variants preserve the original target trajectories and annotations, changes from Standard quantify each tracker's sensitivity to target-evidence degradation.

\paragraph{Overall comparison.}
Among methods evaluated with official implementations and checkpoints, OTSID ranks first in all 16 degraded metric comparisons across the two benchmarks.
Under Extreme degradation, it achieves 87.4/63.6 on RGBT234-TED and 72.9/58.8 on LasHeR-TED, exceeding the best official baselines by 2.9/3.0 and 3.7/3.3 PR/SR points, respectively.
The consistent gains indicate that its robustness is not specific to one dataset.

\paragraph{Robustness across severity grades.}
OTSID remains within 1.1 PR/SR points of Standard through Moderate degradation on both benchmarks.
Under Extreme, its losses are limited to 3.1/3.2 points on RGBT234-TED and 3.3/2.3 points on LasHeR-TED, corresponding to SR retention rates of 95.2\% and 96.2\%.
CADTrack, the strongest official baseline under most degraded settings, loses 6.4/5.0 and 6.6/4.7 points, respectively.
OTSID therefore preserves localization accuracy more effectively as target evidence weakens, becomes misleading, or disappears.

\paragraph{Standard accuracy versus degradation robustness.}
Standard accuracy alone does not determine robustness.
On RGBT234, OTSID is second-best in Standard PR and does not lead Standard SR, yet ranks first under every degraded setting.
On LasHeR, it achieves the best Standard result and the smallest degradation-induced losses.
The minor gains under Mild degradation should be interpreted as stability under weak perturbations rather than a systematic benefit from degradation.

\paragraph{Relation to modality missingness.}
The modality-missing-oriented IPL and reference-only SCDT degrade more sharply under graded target-evidence corruption.
Under Extreme, IPL loses 10.1/8.6 points on RGBT234-TED and 10.0/7.1 points on LasHeR-TED, while SCDT loses 13.8/10.1 and 18.0/11.1 points.
These results reinforce the distinction between modality availability and target-evidence observability: handling an absent stream does not ensure robustness when delivered observations are stale, misleading, or only partially informative.
Together with the training-distribution analysis in the main paper, the results associate OTSID's robustness with observability-tempered state correction rather than binary missingness handling alone.

\subsection{Additional Lifecycle and Failure Analysis}
\label{sec:supp_lifecycle_analysis}

\paragraph{Visualization protocol.}
We provide three additional successful cases and two representative failures.
Each episode is sampled at Normal, Onset, Persistence, Recovery, and the subsequent Normal stage, with three-frame moving-average IoU curves shown over the complete lifecycle.
Dashed boxes denote ground truth, while red, green, orange, and gray boxes denote OTSID, CADTrack, IPL, and ViPT, respectively.

\begin{figure*}[t]
\centering
\includegraphics[width=0.98\textwidth]{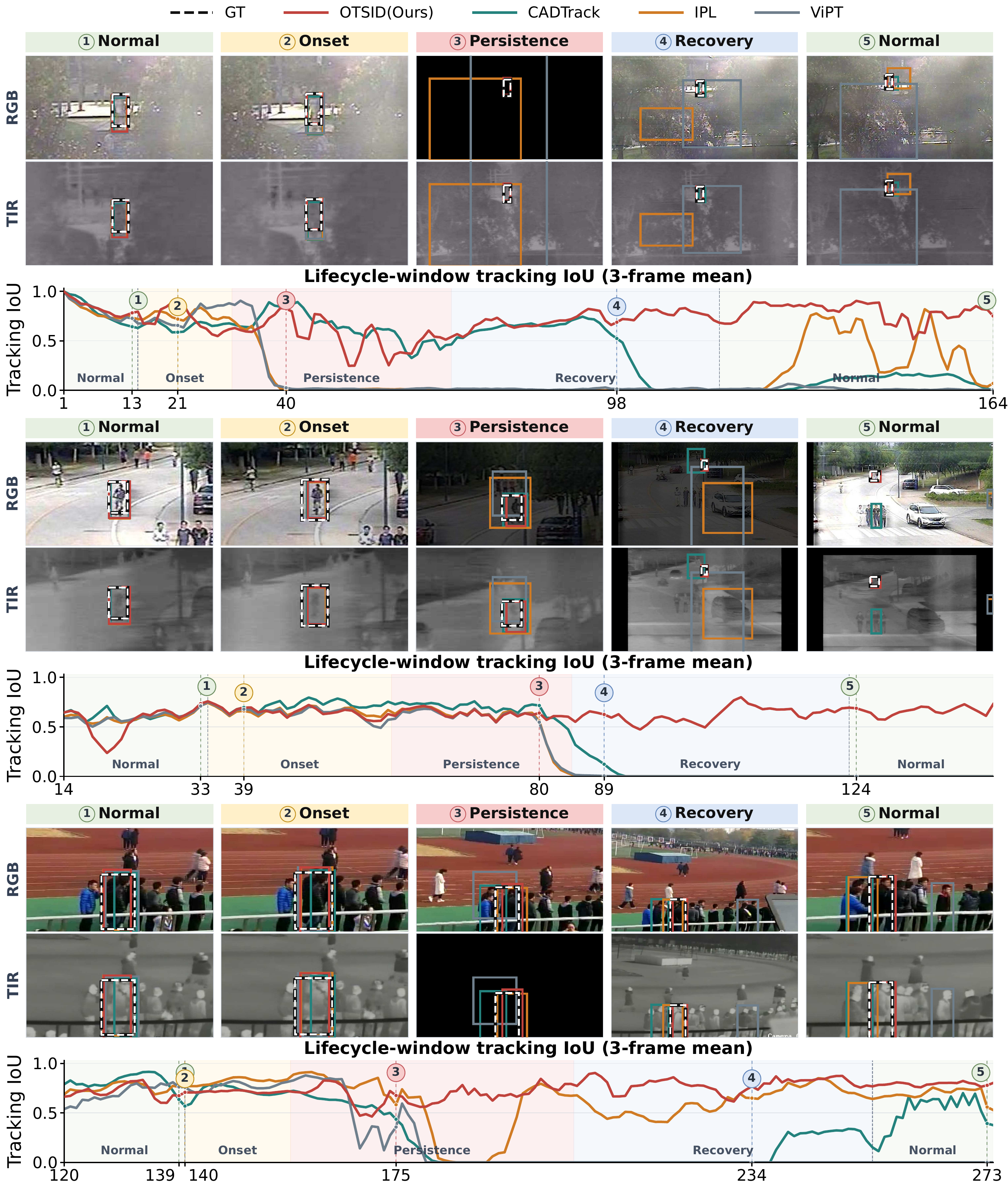}
\caption{Additional successful cases across target-evidence degradation lifecycles. Each case shows paired RGB--T observations at five aligned stages and the corresponding three-frame moving-average IoU curves. OTSID remains more stable during Onset and Persistence and better exploits restored evidence during Recovery.}
\label{fig:supp_lifecycle_success}
\end{figure*}

\paragraph{Successful lifecycle adaptation.}
Figure~\ref{fig:supp_lifecycle_success} shows that competing trackers often accumulate errors during Onset or Persistence and remain inaccurate after valid observations return.
Conventional trackers may continue following degraded or distractor-induced responses, while modality-missing methods mainly address complete stream absence.
OTSID instead attenuates unreliable observation correction through estimated observation strength and relies more on temporal prediction when current evidence weakens.
As target-consistent evidence returns, observation-conditioned correction is restored, supporting stable localization across modalities and degradation patterns.

\begin{figure*}[t]
\centering
\includegraphics[width=0.98\textwidth]{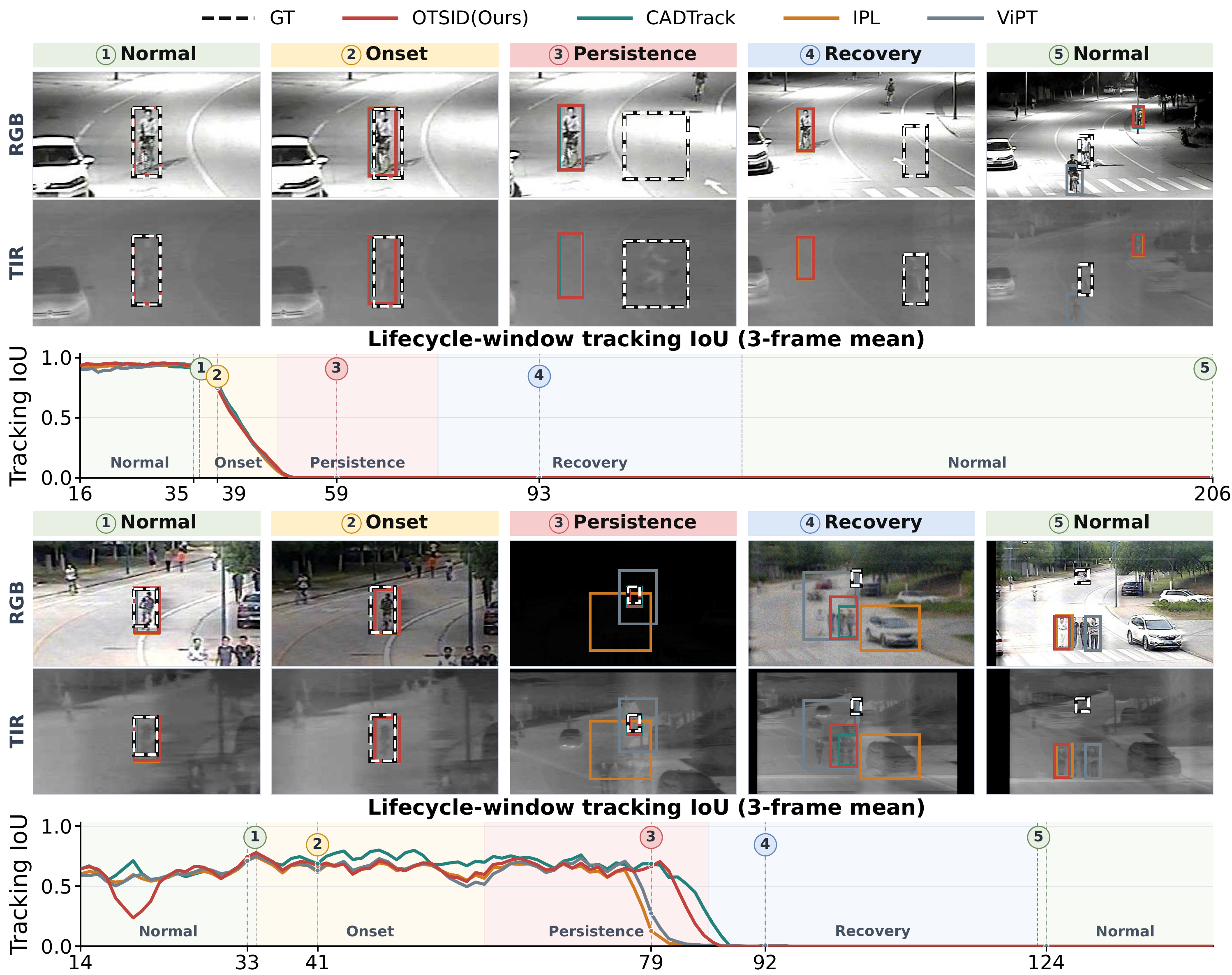}
\caption{Representative OTSID failures under prolonged unreliable evidence. Extended stale observations or sustained dual-modality evidence loss allow temporal-prediction error to accumulate and can prevent recovery after valid observations return.}
\label{fig:supp_lifecycle_failure}
\end{figure*}

\paragraph{Failure modes and limitations.}
Figure~\ref{fig:supp_lifecycle_failure} presents two representative limitations.
In the upper case, prolonged stale observations provide little current motion information, allowing temporal-prediction error to accumulate after observation correction is attenuated.
In the lower case, both modalities lack sufficient target evidence for an extended interval, leaving the temporal prior unable to constrain abrupt or long-horizon motion.
Once the prediction moves beyond the recoverable search region, valid observations may remain inaccessible even after degradation subsides.
OTSID regulates unreliable observation correction but neither reconstructs missing content nor extrapolates target motion indefinitely.
Its benefit therefore diminishes under prolonged evidence loss, motivating longer-horizon motion modeling and explicit search-region expansion or re-detection.

\subsection{Detailed Efficiency Analysis}
\label{sec:supp_efficiency}

\paragraph{DDIM sampling trade-off.}
We evaluate different DDIM sampling lengths using the same checkpoint, fixed Gaussian initialization, and runtime protocol described in Section~\ref{sec:supp_implementation}.
Reverse timesteps are uniformly spaced over the 1,000-step training schedule.

\begin{table}[t]
\centering
\setlength{\tabcolsep}{1.8mm}
\renewcommand{\arraystretch}{1.03}
\begin{tabular}{ccccc}
\toprule
\textbf{Steps} & \textbf{Std. PR/SR} & \textbf{Ext. PR/SR} & \textbf{Latency (ms)} & \textbf{FPS} \\
\midrule
1 & 75.8/60.8 & 71.5/57.6 & 21.1 & 47.4 \\
2 & 76.0/61.0 & 72.4/58.3 & 21.5 & 46.5 \\
4 & 76.2/61.1 & 72.9/58.8 & 22.4 & 44.6 \\
8 & 76.3/61.2 & 73.0/58.9 & 24.2 & 41.3 \\
\bottomrule
\end{tabular}
\caption{Accuracy--efficiency trade-off with different DDIM sampling steps on LasHeR-TED.}
\label{tab:supp_ddim_tradeoff}
\end{table}

Increasing the sampling length from one to four steps improves Extreme performance by 1.4/1.2 PR/SR points, compared with 0.4/0.3 points under Standard.
Eight steps add only 0.1/0.1 points while increasing latency from 22.4 to 24.2 ms.
We therefore use four steps as the robustness--efficiency trade-off.

\paragraph{Component-wise computational cost.}
We decompose per-frame latency into dual-modality encoding, temporal and evidence processing, four-step state-innovation diffusion, and other tracking operations.
All components follow the same batch-one timing protocol.

\begin{table}[t]
\centering
\setlength{\tabcolsep}{3.2mm}
\renewcommand{\arraystretch}{1.03}
\begin{tabular}{lcc}
\toprule
\textbf{Component} & \textbf{Latency (ms)} & \textbf{Share (\%)} \\
\midrule
Dual encoders & 17.4 & 77.7 \\
Temporal and evidence & 2.0 & 8.9 \\
Four-step diffusion & 1.8 & 8.0 \\
Other operations & 1.2 & 5.4 \\
\midrule
Total & 22.4 & 100.0 \\
\bottomrule
\end{tabular}
\caption{Component-wise inference cost of OTSID.}
\label{tab:supp_component_cost}
\end{table}

The dual encoders dominate runtime at 17.4 ms, or 77.7\% of total latency.
Temporal and evidence processing requires 2.0 ms, while four-step diffusion adds 1.8 ms because it operates on a four-dimensional state innovation rather than image- or feature-level tensors.
The complete tracker runs at 44.6 FPS, showing that state-level diffusion introduces limited additional cost.

\end{document}